\pdfoutput=1
\documentclass[11pt]{article}

\usepackage[letterpaper,margin=1in]{geometry}
\usepackage[T1]{fontenc}
\usepackage[utf8]{inputenc}
\usepackage{amsmath,amssymb,amsthm}
\usepackage{newtxtext,newtxmath}

\IfFileExists{microtype.sty}{\usepackage{microtype}}{}
\usepackage{graphicx}
\usepackage[table]{xcolor}
\usepackage{booktabs,array,dcolumn,multirow}
\usepackage[font=small,labelfont=bf]{caption}
\usepackage{placeins}
\usepackage[round,authoryear]{natbib}
\usepackage{fancyhdr}
\usepackage{hyperref}

\definecolor{preprintCite}{HTML}{2B5B84}
\definecolor{preprintRef}{HTML}{9B2226}
\definecolor{preprintURL}{HTML}{34495E}
\definecolor{preprintRule}{HTML}{B6BBC0}
\definecolor{spkdTint}{HTML}{E6E6E6}
\hypersetup{
  pdftitle={Lock the Start, Soften the Rest: Split-Position Knowledge Distillation for Input-Free Continual Learning},
  pdfauthor={Zhiyuan Gu, Qinglin Ye, Yu Fu, Shilong Xu, Xingyu Guo, Wenchao Du, Mingxue Liao},
  colorlinks=true,
  citecolor=preprintCite,
  linkcolor=preprintRef,
  urlcolor=preprintURL
}

\newcommand{\longbenchmark}{Long-Seq CL}

\newcolumntype{G}{p{5pt}}

\title{Lock the Start, Soften the Rest:\texorpdfstring{\\}{ }%
  Split-Position Knowledge Distillation\texorpdfstring{\\}{ }%
  for Input-Free Continual Learning}

\author{%
  \textbf{Zhiyuan Gu}\textsuperscript{1,2,*},
  \textbf{Qinglin Ye}\textsuperscript{2,3,*},
  \textbf{Yu Fu}\textsuperscript{2,4,*}\\[2pt]
  \textbf{Shilong Xu}\textsuperscript{1,2},
  \textbf{Xingyu Guo}\textsuperscript{1,2},
  \textbf{Wenchao Du}\textsuperscript{2},
  \textbf{Mingxue Liao}\textsuperscript{1,\textdagger}\\[6pt]
  {\footnotesize
    \textsuperscript{1}\,Institute of Automation, Chinese Academy of Sciences\quad
    \textsuperscript{2}\,University of Chinese Academy of Sciences\\
    \textsuperscript{3}\,Institute of Computing Technology, Chinese Academy of Sciences\\
    \textsuperscript{4}\,Shenzhen Institutes of Advanced Technology, Chinese Academy of Sciences}\\[3pt]
  {\footnotesize
    \textsuperscript{*}\,Equal contribution.\quad
    \textsuperscript{\textdagger}\,Corresponding author: \texttt{mingxue.liao@ia.ac.cn}}%
}
\date{}

\makeatletter
\renewcommand{\maketitle}{%
  \par\noindent{\color{preprintRule}\rule{\linewidth}{0.5pt}}\par
  \vspace{0.65em}%
  {\centering\LARGE\bfseries\@title\par}%
  \vspace{0.65em}%
  \noindent{\color{preprintRule}\rule{\linewidth}{0.5pt}}\par
  \vspace{0.72em}%
  {\centering\normalsize\@author\par}%
  \vspace{0.38em}%
}
\makeatother

\begin{document}
\maketitle

\begin{abstract}

Can a frozen teacher preserve earlier tasks when it sees their answers without their original inputs? Under a strictly input-free protocol, we store only task prompts and compact output prototypes, requiring just 1.73~KiB for all stored intent labels. Applying uniform distillation across every output position works well on short streams, yet accuracy degrades as tasks accumulate, as labels compete under a shared prompt, or when adaptation updates only the low-rank adapter's output factor. Because unrelated current text can reorder the teacher's first-token preferences while a supplied answer prefix shifts deep-layer attention away from the input, continuation gradients retain useful direction even though their norms grow disproportionately in the output factor at unit temperature. \textbf{S}plit-\textbf{P}osition \textbf{K}nowledge \textbf{D}istillation (SPKD) follows this asymmetry by protecting valid first-token probability mass with a one-sided lock and distilling softened continuation distributions. Under a shared prompt, SPKD outperforms sequential fine-tuning and uniform distillation, reaching 73.22\% exact match with orthogonal updates at the 8B scale while producing the fewest invalid outputs. It delivers its largest gain of 12.42 points when combined with an adapter that updates only the output factor, leads the fifteen-task classification stream with orthogonal updates, and strengthens retention across repeated mixed-generation runs.

\end{abstract}

\section{Introduction}
\label{sec:introduction}

Continual learners must preserve earlier tasks without retaining access to past training examples. Existing approaches address this constraint in three ways: (1) experience replay stores historical inputs; (2) generative replay reconstructs or synthesizes them in an additional generation stage, as in LAMOL and Self-Synthesized Rehearsal \citep{sun2020lamol,huang-etal-2024-mitigating}; and (3) parameter regularization or subspace isolation constrains adapter updates without matching past output distributions \citep{wang-etal-2023-orthogonal,yang-etal-2025-parameter,liang2024inflora}. We study the strictly input-free setting, in which the learner neither stores nor synthesizes historical inputs.

Surrogate prototype distillation retains only historical prompts and compact output paths, requiring 1.73~KiB for classification labels and about 260~KiB for frozen generation paths. On classification streams, a frozen teacher scores stored labels on unrelated text from the current task. Applying these teacher distributions uniformly across all output positions, which we call UniKD, performs strongly on short task-specific streams, yet loses accuracy when tasks accumulate, when all seen classes compete under a shared prompt, or when the adapter updates only its output factor. Once the original input is gone, which parts of a frozen teacher's predictions remain reliable?

\begin{figure}[!t]
  \centering
  \includegraphics[width=\textwidth]{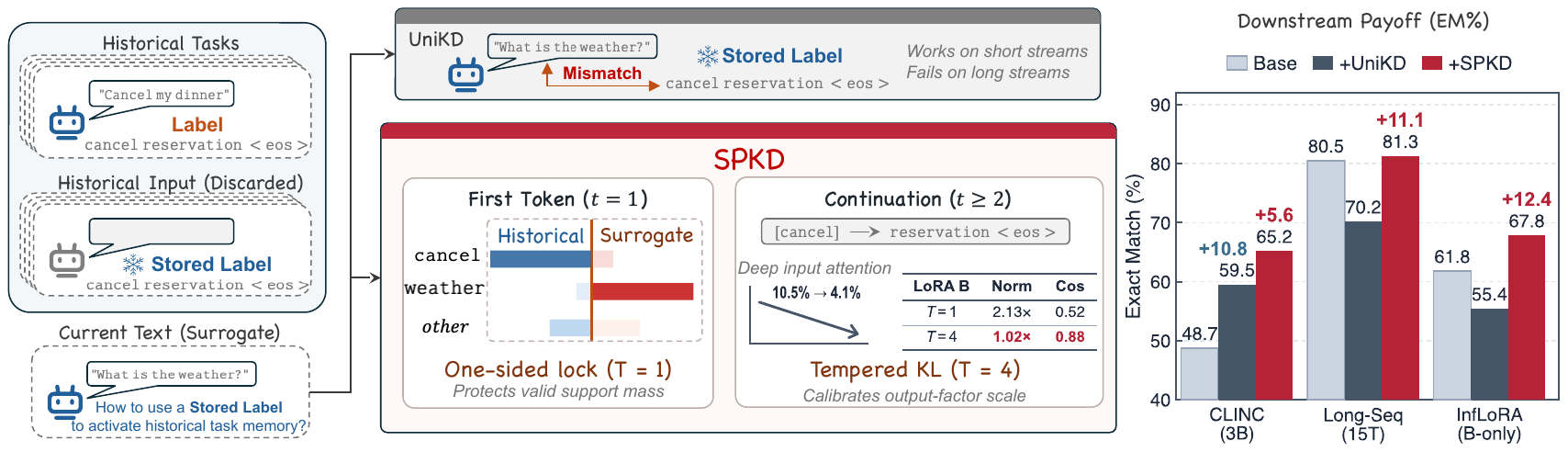}
  \caption{Input-free surrogate distillation and position asymmetry. On the left and in the middle, input mismatch inverts first-token rankings, while a supplied prefix stabilizes continuation and shifts deep-layer attention. This motivates SPKD's one-sided first-token lock and tempered continuation KL. The attention and LoRA $B$ measurements come from Qwen3-8B CLINC150, with cosines computed at the same temperature. The bars on the right show downstream exact match on Qwen2.5-3B. UniKD helps on CLINC150 yet degrades performance on 15-task Long-Seq CL and $B$-only InfLoRA, while SPKD leads in all three settings.}
  \label{fig:method-overview}
\end{figure}

The answer depends on position within the output sequence (Figure~\ref{fig:method-overview}). Because unrelated text alters how the teacher begins an answer, first-token preferences can invert, whereas a supplied answer prefix shifts deep-layer attention away from the input and stabilizes subsequent tokens. Even with that prefix, unit-temperature continuation gradients amplify disproportionately in the output factor of Low-Rank Adaptation (LoRA). SPKD follows this asymmetry by protecting total probability mass on the valid first-token support at unit temperature and softening the remaining continuation, including the end-of-sequence token. For open generation, the same split objective scores frozen paths sampled from an empty input field, while an adapter that updates only the output factor provides a direct test of the mechanism.

We make three contributions. \textbf{Gradient geometry.} Across four model families, we separate first-token ranking distortion from continuation norm amplification and characterize how both LoRA factors respond to temperature. \textbf{Input-free distillation.} We translate this position asymmetry into a single split objective covering both stored classification labels and frozen open-generation paths. \textbf{Continual adaptation.} We evaluate four continual LoRA update rules and show where fixed softening improves transfer and where backbone gradient scaling limits it.

\section{Problem Setting}
\label{sec:problem-setting}

\subsection{Input-Free Generative Continual Learning}

At task $k$, the learner receives the current instruction, inputs, and targets, along with output prototypes from earlier tasks and a frozen copy of the previous adapter. LoRA updates only the student adapter and holds the backbone weights $W_0$ fixed. Following \citet{hu2022lora}, an adapter with rank $r$, scale $\alpha$, input factor $A$, and output factor $B$ changes a linear layer to $W_0+(\alpha/r)BA$. Task-specific prompts identify the relevant labels, whereas a shared prompt leaves the student to choose from all classes seen so far.

\subsection{Label-Only Prototypes and Gradient Fidelity}

A surrogate input supplies current-task text under a historical prompt, allowing both models to score a stored label without the original input. At each position $t$ of a path of length $L$, both models receive the same target prefix, and the path includes the end-of-sequence token (EOS). We write $p_{T,t}^{(T)}$ and $p_{S,t}^{(T)}$ for the teacher and student distributions at temperature $T$. The mean unit-temperature Kullback-Leibler (KL) divergence along one path is
\[
\ell_{\mathrm{uni}}=\frac1L\sum_{t=1}^L
 D_{\mathrm{KL}}\!\left(p_{T,t}^{(1)}\Vert p_{S,t}^{(1)}\right).
\]
UniKD applies uniform distillation at every position and averages the path losses with equal weight per prototype.

Mean adapter gradients on historical and surrogate inputs give $g_{\mathrm{oracle}}$ and $g_{\mathrm{surr}}$, respectively. Their cosine measures directional agreement, while their norm ratio measures relative scale. We use the same temperature for both gradients so that the comparison isolates the effect of replacing the input (Appendix~\ref{app:alignment}).

\section{Gradient Geometry of Surrogate Prototype Distillation}
\label{sec:gradient-geometry}

\subsection{First-Token and Continuation Asymmetry}
\label{sec:root-continuation-asymmetry}

The original input matters most when the teacher decides how to begin an answer. Under a shared prompt, first-token gradients from surrogate and historical inputs align poorly at both Qwen scales, whereas a supplied answer prefix provides lexical and syntactic context for subsequent tokens. With that prefix held fixed, real current-task text preserves continuation alignment far better than random tokens or an empty input (Table~\ref{tab:carrier-fidelity}, Appendix~\ref{app:alignment}). On Qwen3-8B, attention to historical text drops from 10.5\% to 4.1\% in the deepest third of layers during continuation even as the model-wide mean stays nearly constant (Figure~\ref{fig:gradient-measurements}a), and the 3B model exhibits the same depth shift (Appendix Figure~\ref{fig:layerwise-scale}).

\begin{figure}[!htbp]
  \centering
  \includegraphics[width=0.58\textwidth]{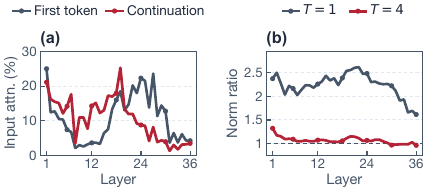}
  \caption{Qwen3-8B on CLINC150. (a) Attention to historical input at the first token in slate and during continuation in crimson. (b) Surrogate-to-historical norm ratios of continuation gradients for LoRA $B$ at $T=1$ in slate and $T=4$ in crimson. Shading marks layers 25 to 36, and continuation includes EOS.}
  \label{fig:gradient-measurements}
\end{figure}

\begin{table}[!htbp]
  \centering
  \small
  \begin{tabular}{@{}lrr@{}}
    \toprule
    Surrogate carrier & Qwen2.5-3B & Qwen3-8B \\
    \midrule
    Real current-task text & 0.843 & 0.562 \\
    Random token noise & 0.738 & 0.393 \\
    Empty input text & 0.347 & 0.091 \\
    \bottomrule
  \end{tabular}
  \caption{Continuation gradient cosine with the oracle across surrogate carriers on CLINC150 at unit temperature. The labels and checkpoints are fixed while the input text varies.}
  \label{tab:carrier-fidelity}
\end{table}

\subsection{Exact First-Token KL Decomposition}
\label{sec:first-token-kl}

Unrelated text changes the teacher's preferences within the valid first-token support. Let $\mathcal{V}_S$ denote that support in the vocabulary $\mathcal{V}$. For teacher and student distributions $p_T$ and $p_S$, define the support masses $P_T=\sum_{v\in\mathcal{V}_S} p_T(v)$ and $P_S=\sum_{v\in\mathcal{V}_S} p_S(v)$. For $X\in\{T,S\}$, the conditional distribution $\tilde p_X^{\mathrm{in}}$ divides $p_X$ by $P_X$ on $\mathcal{V}_S$, and $\tilde p_X^{\mathrm{out}}$ divides it by $1-P_X$ on the complement. The KL chain rule gives
\[
\begin{aligned}
 D_{\mathrm{KL}}(p_T\Vert p_S)
    &= \mathcal L_{\mathrm{sup}}+\mathcal L_{\mathrm{in}}+\mathcal L_{\mathrm{out}},\\
 \mathcal L_{\mathrm{sup}}
    &=D_{\mathrm{KL}}\bigl(\mathrm{Ber}(P_T)\Vert\mathrm{Ber}(P_S)\bigr),\\
 \mathcal L_{\mathrm{in}}
    &=P_T D_{\mathrm{KL}}\bigl(\tilde p_T^{\mathrm{in}}\Vert\tilde p_S^{\mathrm{in}}\bigr),\\
 \mathcal L_{\mathrm{out}}
    &=(1-P_T)D_{\mathrm{KL}}\bigl(\tilde p_T^{\mathrm{out}}\Vert\tilde p_S^{\mathrm{out}}\bigr).
\end{aligned}
\]
At a fixed temperature, the conditional terms tie the student's ranking to the teacher's ranking on mismatched text. Decoupled Knowledge Distillation (DKD) groups a single target against the remaining classes \citep{zhao2022decoupled}, so it still transfers the ranking among other tokens in the support. This can skew the output distribution toward one label, as uniform distillation does on Word-in-Context (WiC), as shown in Appendix~\ref{app:per-task}.

Under a shared prompt, the support expands when new labels appear, although the teacher may give those labels little probability. A symmetric mass penalty then pushes down the student's support mass whenever it exceeds the teacher's. The one-sided lock leaves that mass unchanged and uses current examples to learn distinctions among labels.

\subsection{Continuation Gradient Amplification and Temperature}
\label{sec:temperature-linearization}

Although the answer prefix stabilizes continuation direction, it leaves gradient scale uncalibrated. Both properties govern continual learning. Direction determines which adapter parameters the surrogate loss moves, whereas scale determines how strongly distillation competes with supervision on the current task. On Qwen3-8B, the LoRA output factor $B$ carries 88.6\% of the squared-norm increase, concentrated in the deepest third of layers, because each layer multiplies well-aligned input features by an enlarged probability residual induced by the surrogate text (Appendix~\ref{app:temperature-analysis}).

Temperature scaling reshapes both the continuation target and its gradient norm. On Qwen3-8B, raising the continuation temperature from $T=1$ to $T=4$ brings the LoRA $B$ norm ratio down from above two to near unity while lifting directional alignment close to 0.9 (Figures~\ref{fig:gradient-measurements}b and~\ref{fig:temp-matrix}). Across architectures, however, the same fixed temperature produces distinct scaling behavior: Gemma approaches its historical norm, Llama shrinks well below unity, T5 already starts below unity on DBpedia, and extreme unit-temperature amplification on tasks such as MNLI drops well below unity at $T=4$ (Appendix Tables~\ref{tab:continuation-full} and~\ref{tab:cross-family}). These measurements predict both where fixed softening should recover accuracy and where it risks under-scaling updates.

\begin{figure}[!htbp]
  \centering
  \includegraphics[width=\textwidth]{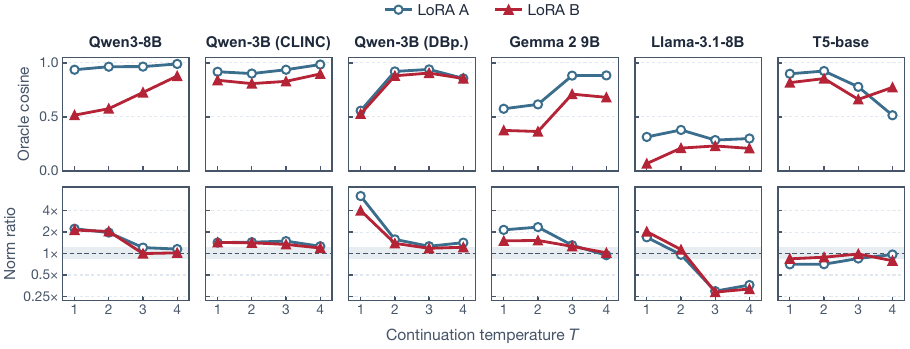}
  \caption{Continuation temperature sweeps for LoRA $A$ and $B$ across six model and task settings. Each gradient is compared with the historical oracle at the same temperature. The logarithmic norm-ratio axis shades the band from 0.85 to 1.25.}
  \label{fig:temp-matrix}
\end{figure}

\section{SPKD}
\label{sec:st-pkd}

\begin{figure}[t]
  \centering
  \includegraphics[width=\textwidth,pagebox=mediabox]{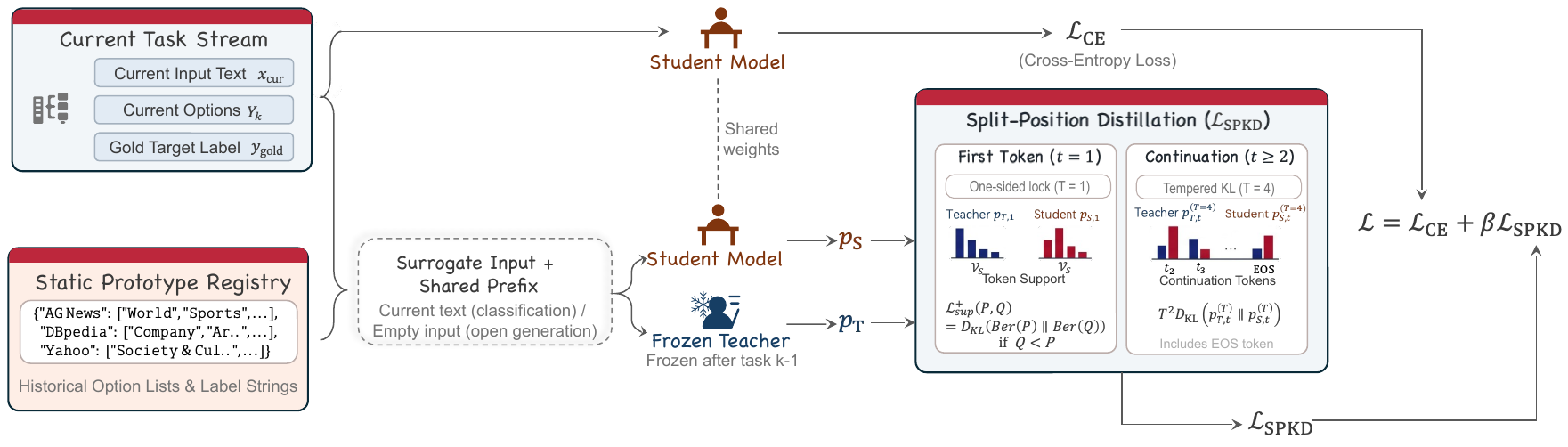}
  \caption{SPKD scores stored labels or frozen output paths with a shared prefix. The support lock acts on the first token, and tempered distillation covers the continuation. The mean length-normalized prototype loss augments supervision on current targets. The diagram denotes this mean as $\mathcal{L}_{\mathrm{SPKD}}=\frac{1}{B}\sum_{i}\ell_{i}^{\mathrm{proto}}$, as defined in Section~\ref{sec:tempered-objective}.}
  \label{fig:st-pkd-architecture}
\end{figure}

SPKD assigns distinct targets to the first token and the continuation, using each prototype for distillation and the current examples for supervision (Figure~\ref{fig:st-pkd-architecture}).

\subsection{Prompt-Conditioned Support Construction}

The historical prompt defines the valid first-token support. For prompt $q$, the support $S_k(q)$ contains the distinct first tokens of all seen labels with the same instruction and options. Each task-specific prompt retains its own support, whereas the support for a shared prompt grows with the classes. The teacher scores each stored label on current text under its historical prompt, supplying the total mass that the student should preserve.

\subsection{One-Sided Support Lock at Unit Temperature}

The support lock acts \textbf{only when the student gives valid first tokens less mass than the teacher}. Let $P$ and $Q$ denote the teacher's and student's valid first-token masses at unit temperature. Write $B(P,Q)=D_{\mathrm{KL}}(\mathrm{Ber}(P)\Vert\mathrm{Ber}(Q))$. Then
\[
 \mathcal L_{\mathrm{sup}}^{+}(P,Q)=
   \begin{cases}
     B(P,Q), & Q<P,\\
     0, & Q\ge P.
   \end{cases}
\]
The active derivative $(Q-P)/[Q(1-Q)]$ approaches zero as $Q$ reaches $P$, so the penalty switches off smoothly.

\newcounter{proposition}
\refstepcounter{proposition}\label{prop:support-lock}
\noindent\textbf{Proposition \theproposition.}
For finite logits and a nonempty proper support, the loss is continuously differentiable and depends only on $P$ and $Q$. The gradient vanishes for $Q\ge P$. For $Q<P$, it is nonpositive on the support and nonnegative outside (Appendix~\ref{app:support-verification}).

The lock leaves rankings within the support unspecified, so current examples teach the student how to allocate mass among older and newly learned labels.

\suppressfloats[t]

\subsection{Tempered Continuation Distillation and Training Objective}
\label{sec:tempered-objective}

We apply temperature scaling after the first token and average over the full trajectory so each prototype receives equal weight. For prototype $i$, whose path has length $L_i$, the loss is
\[
 \ell_i^{\text{proto}}
  = \frac{1}{L_i}\biggl(\mathcal{L}_{\text{sup},i}^{+}
     +T^2\sum_{t=2}^{L_i}D_{\text{KL}}\!\left(
                p_{T,i,t}^{(T)}\Vert p_{S,i,t}^{(T)}\right)\biggr).
\]
Following \citet{hinton2015distilling} and \citet{zhao2022decoupled}, all main SPKD runs fix the continuation temperature at $T=4$ so that no historical inputs are used for tuning, leaving the architecture-dependent scaling response documented in Section~\ref{sec:temperature-linearization} untouched. Combining the mean prototype loss over $B$ prototypes with negative log-likelihood supervision over $N_{\text{gold}}$ current target tokens gives
\[
 \mathcal{L}=-\frac{1}{N_{\mathrm{gold}}}\sum_{i,t}
       \log p_{S,i,t}^{\mathrm{gold}}
       +\frac{\beta}{B}\sum_i\ell_i^{\mathrm{proto}},
\]
where $\beta$ balances distillation against current-task supervision (Section~\ref{sec:experimental-setup}) and Appendix Algorithm~\ref{alg:st-pkd} summarizes the full update loop. On each stored label, continuation distillation supervises both answer completion and stopping at EOS, while normalizing by the full path length $L_i$ ensures that a prototype's weight remains constant whether or not the first-token lock activates.

\subsection{Synthetic Prototypes for Open Generation}
\label{sec:synthetic-prototypes}

At the end of each open-generation task, the frozen teacher samples up to $M$ distinct output paths from its format prompt with an empty input field, preserving natural EOS where present while single-token labels retain their fixed path and EOS. Whereas short classification labels benefit from real current text as a carrier (Table~\ref{tab:carrier-fidelity}), mixed generation spans multiple languages, code, summaries, and reasoning formats where cross-domain text can conflict with the target schema. Leaving the input empty during both sampling and subsequent teacher scoring avoids format interference and lets the longer generated prefixes supply context. At task $k$, the valid first-token support for each synthetic path is the smallest set of top teacher tokens whose cumulative probability reaches at least $p$, while continuation retains the same tempered KL objective used for labels.

\section{Experiments}
\label{sec:experiments}

\subsection{Benchmarks and Protocol}
\label{sec:experimental-setup}

We vary task count and prompt specificity across three classification streams. Standard CL covers five tasks with task-specific label sets. Long-Seq CL extends this setting to fifteen tasks \citep{zhang2015character,razdaibiedina2023progressive,wang-etal-2023-orthogonal}, and CLINC150 evaluates all seen intents under one shared prompt \citep{larson-etal-2019-evaluation}. Exact match (EM) requires both the gold label and EOS, whereas the invalid count (Inv) tracks malformed outputs that fall outside the allowed label space or fail to terminate. For mixed generation, TRACE-8 interleaves classification with summarization, code, reasoning, and simplification \citep{wang2023trace}. We evaluate both task orders on identical test examples using overall performance (OP) and backward transfer (BWT) \citep{lopezpaz2017gradient}.

External baselines include SeqLoRA, O-LoRA, N-LoRA, InfLoRA, and Learning without Forgetting (LwF) \citep{hu2022lora,wang-etal-2023-orthogonal,yang-etal-2025-parameter,liang2024inflora,li2018learning}. All methods share the first-task adapter within each order and use greedy decoding. UniKD and SPKD share fixed weights and sampling budgets, with $\beta=0.10$ for classification, $\beta=0.50$ for standalone mixed generation, and $\beta=0.25$ with O-LoRA, while SPKD uses $T=4$ \citep{zhao2022decoupled} and open-generation defaults $p=0.90$ and $M=32$. Appendices~\ref{app:training-details}, \ref{app:protocol-tables}, and~\ref{app:stats} specify training, evaluation, and statistical significance tests.

\subsection{Main Continual Learning Results}
\label{sec:main-results}

\begin{table}[!htbp]
  \centering
  \renewcommand{\arraystretch}{0.82}
  \small
  \setlength{\tabcolsep}{4pt}

  \begin{tabular}{l*{8}{r}}
    \toprule
    Method & \multicolumn{2}{c}{Standard CL} & \multicolumn{2}{c}{Long-Seq CL} & \multicolumn{2}{c}{CLINC150} & \multicolumn{2}{c}{TRACE-8} \\
\cmidrule(lr){2-3}\cmidrule(lr){4-5}\cmidrule(lr){6-7}\cmidrule(lr){8-9}
     & \multicolumn{1}{c}{EM$\uparrow$} & \multicolumn{1}{c}{Inv$\downarrow$} & \multicolumn{1}{c}{EM$\uparrow$} & \multicolumn{1}{c}{Inv$\downarrow$} & \multicolumn{1}{c}{EM$\uparrow$} & \multicolumn{1}{c}{Inv$\downarrow$} & \multicolumn{1}{c}{OP$\uparrow$} & \multicolumn{1}{c}{BWT$\uparrow$} \\
    \midrule
    SeqLoRA & 77.01 & 107 & 80.50 & 127 & 48.73 & 369 & 53.27 & $-6.35$ \\
    LwF & 77.46 & 30 & 81.11 & 183 & 53.91 & 394 & 53.42 & $-6.95$ \\
    O-LoRA & 76.02 & 358 & 80.43 & 120 & 46.64 & 765 & 56.03 & $-2.23$ \\
    N-LoRA & 76.51 & 8 & 80.45 & 22 & 31.20 & 1,300 & 53.94 & $-5.43$ \\
    InfLoRA & 70.79 & 1,799 & 78.58 & 479 & 61.78 & 442 & 55.45 & $-1.89$ \\
    \midrule
    \multicolumn{9}{l}{\textit{Surrogate prototype distillation (Ours)}} \\
    UniKD & \textbf{77.95} & \textbf{0} & 70.16 & 27 & 59.51 & \textbf{135} & 55.29 & $-3.66$ \\
    \rowcolor{gray!10} SPKD & 77.54 & 1 & 81.27 & 17 & 65.16 & 359 & 56.76 & $-2.12$ \\
    O-LoRA + UniKD & 77.66 & 3 & 77.25 & \textbf{12} & 60.09 & 233 & 57.55 & $-1.01$ \\
    \rowcolor{gray!10} O-LoRA + SPKD & 77.07 & 1 & \textbf{81.83} & 17 & \textbf{67.38} & 428 & \textbf{58.63} & $\mathbf{-0.57}$ \\
    \bottomrule
  \end{tabular}
  \caption{Qwen2.5-3B results. Bold marks the best reported continual-learning result for each metric. TRACE-8 uses the default order. Joint training (MTL) reaches 79.80 EM with 1 invalid answer on Standard CL and 97.29 EM with 16 on CLINC150. UniKD weights prototypes equally on all four benchmarks. UniKD$_4$ yields 77.98 EM and 58 invalid outputs on Long-Seq CL (Appendix Table~\ref{tab:long-weight-lock}) and 45.67 EM and 452 invalid outputs on CLINC150 (Table~\ref{tab:component-ablations}).}
  
\label{tab:main-results}
\end{table}

\textbf{Task horizon and prompt specificity govern when uniform surrogate distillation breaks down} (Table~\ref{tab:main-results}). On the five-task stream, task-specific prompts allow stored labels to work effectively even under UniKD, which leads with zero invalid outputs. Once the stream extends to fifteen tasks, however, UniKD drops more than ten points below sequential fine-tuning, whereas SPKD recovers accuracy above sequential fine-tuning with few invalid outputs and reaches a stream-leading 81.83\% with O-LoRA, driven largely by gains on MNLI and WiC (Appendix Table~\ref{tab:per-task-results}).

\textbf{Shared-prompt competition amplifies the advantage of splitting the loss}. Because CLINC150 requires choosing across all intents seen so far under one prompt, SPKD outperforms sequential fine-tuning by 16.42 points and UniKD by 5.64 points, rising further when combined with O-LoRA (Table~\ref{tab:main-results}). Although standalone SPKD emits more invalid strings than UniKD here, the constrained-decoding control in Section~\ref{sec:ablations} confirms that its advantage reflects stronger discrimination among valid labels.

\textbf{On mixed generation, splitting the loss consistently strengthens retention across both task orders}. Combined with O-LoRA, SPKD achieves the highest default-order overall performance at 58.63 and matches the uniform combination in reverse order, where stronger final-task performance offsets weaker early retention. Across three default-order runs, standalone SPKD gains 2.64 points in overall performance and 3.27 points in backward transfer over UniKD, primarily by preserving performance acquired earlier while leaving initial acquisition nearly unchanged (Table~\ref{tab:trace-acquisition} and Appendix Tables~\ref{tab:trace-detail} and~\ref{tab:trace-reverse-detail}).

\begin{table}[!htbp]
  \centering
  \footnotesize
  \renewcommand{\arraystretch}{0.88}
  \setlength{\tabcolsep}{7pt}
  \begin{minipage}[t]{.52\linewidth}
  \vspace{0pt}
  \centering
  \begin{tabular}{@{}lccc@{}}
    \toprule
    Comparison & $\Delta\mathrm{Acq}_{\mathrm{old}}$ & $\Delta\mathrm{BWT}\vphantom{_{\mathrm{old}}}$ & $\Delta\mathrm{AP}_{\mathrm{old}}$ \\
    \midrule
    Standalone, Default & $+0.01$ & $+1.54$ & $+1.55$ \\
    Standalone, Reverse & $+0.22$ & $+1.03$ & $+1.25$ \\
    With O-LoRA, Default & $+0.87$ & $+0.44$ & $+1.30$ \\
    With O-LoRA, Reverse & $+1.18$ & $-1.38$ & $-0.20$ \\
    \bottomrule
  \end{tabular}
  \end{minipage}\hspace{1.2em}%
  \begin{minipage}[t]{.29\linewidth}
  \vspace{0pt}
  \centering
  \begin{tabular}{@{}lc@{}}
    \toprule
    \multicolumn{2}{@{}l}{\textit{Standalone, Default (3 runs)}} \\
    \midrule
    Metric & Mean $\pm$ SD \\
    \midrule
    $\Delta\mathrm{OP}$ & $+2.64 \pm 1.06$ \\
    $\Delta\mathrm{BWT}$ & $+3.27 \pm 1.62$ \\
    $\Delta\mathrm{Acq}_{\mathrm{old}}$ & $-0.31 \pm 0.35$ \\
    $\Delta\mathrm{AP}_{\mathrm{old}}$ & $+2.96 \pm 1.28$ \\
    \bottomrule
  \end{tabular}
  \end{minipage}\par
  \caption{TRACE-8 differences relative to UniKD. Differences are SPKD minus UniKD. Earlier scores cover seven tasks and O-LoRA uses $\beta=0.25$. $\mathrm{Acq}_{\mathrm{old}}$ and $\mathrm{AP}_{\mathrm{old}}$ denote the mean acquisition and final scores across the first seven tasks. SD is the sample standard deviation. Values are rounded independently.}
  \label{tab:trace-acquisition}
\end{table}

\subsection{Mechanism Validation and Gain Decomposition}
\label{sec:ablations}
\label{sec:trace-results}

\begin{figure}[!htbp]
  \centering
  \includegraphics[width=\textwidth]{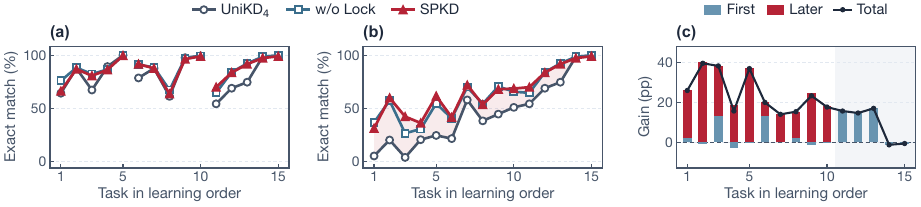}
  \caption{CLINC150 on Qwen2.5-3B. (a) First recorded exact match after each five-task group. (b) Exact match after task 15, comparing $\mathrm{UniKD}_{4}$ in gray circles, w/o Lock in slate squares, and SPKD in crimson triangles. (c) SPKD's gain over $\mathrm{UniKD}_{4}$ by task, split into the first recorded gap in steel blue, changes during later training in crimson, and their sum as black points. Tasks 11 to 15 are first evaluated at the endpoint. Removing first-token KL adds 17.47 points and the one-sided lock adds 2.02 points. Appendix Figure~\ref{fig:clinc-causal-grid} gives the full decomposition.}
  \label{fig:clinc-decomp}
\end{figure}

\textbf{Component attribution.} Removing first-token KL accounts for most of the shared-prompt recovery, while restoring the one-sided lock adds a reliable margin across three runs, lifting exact match by 1.44 points on average over softened continuation alone while keeping invalid counts comparable (Figure~\ref{fig:clinc-decomp} and Table~\ref{tab:component-ablations}). Replacing the one-sided lock with a symmetric mass penalty degrades both accuracy and validity on average across the runs (Appendix Table~\ref{tab:component-ablations-full}). SPKD leads the reported methods in both class permutations (Appendix Table~\ref{tab:class-ordering}).

\textbf{Target softening versus scale matching.} Softening the continuation contributes beyond shrinking update magnitude. Lowering the distillation weight to match unit-temperature continuation gradient scale improves long-label retention on Qwen3-8B, yet SPKD achieves higher overall accuracy by also reshaping supervision across shorter labels. Additional temperature ablations further separate continuation softening from the first-token objective (Table~\ref{tab:component-ablations} and Appendix Table~\ref{tab:component-ablations-full}).

\textbf{Ruling out alternative explanations.} Three targeted controls isolate where the gains originate (Appendix Tables~\ref{tab:constrained-decoding}, \ref{tab:long-weight-lock}, and~\ref{tab:trace-fixed-path}). First, prefix-trie decoding eliminates invalid outputs while preserving SPKD's exact-match lead over the evaluated UniKD checkpoints at both scales, ruling out formatting artifacts. Second, lowering UniKD's distillation weight on Long-Seq CL still leaves accuracy well below sequential fine-tuning, whereas removing the lock from SPKD leaves accuracy nearly unchanged while multiplying invalid outputs more than twelvefold, showing that splitting cannot be reduced to weaker uniform distillation and that the lock preserves validity on long streams. Third, when all objectives reuse identical frozen paths from default-order UniKD on TRACE-8, softened continuation KL outperforms hard targets and adding the first-token lock yields the best retention, ruling out differences in sampled paths.

\begin{table}[!htbp]
  \centering
  \footnotesize
  \renewcommand{\arraystretch}{0.88}
  \setlength{\tabcolsep}{8pt}
  \begin{minipage}{0.76\linewidth}
  \centering

  \begin{tabular}{l*{2}{r}}
    \toprule
    Objective & EM$\uparrow$ & Inv$\downarrow$ \\
    \midrule
    \multicolumn{3}{@{}l}{\textit{Qwen2.5-3B}} \\
    SeqLoRA & 48.73 & 369 \\
    UniKD$_4$ & 45.67 & 452 \\
    DKD & 45.20 & 467 \\
    w/o Cont. & 49.98 & 593 \\
    w/o Lock & 63.13 & 361 \\
    SymLock & 57.44 & 658 \\
    \rowcolor{spkdTint} SPKD$_2$ & 61.47 & 444 \\
    \rowcolor{spkdTint} SPKD & \textbf{65.16} & \textbf{359} \\
    \midrule
    \multicolumn{3}{@{}l}{\textit{Qwen2.5-3B, 3 runs}} \\
    w/o Lock & $63.33\pm2.63$ & $366.7\pm20.1$ \\
    SymLock & $59.19\pm2.95$ & $615.3\pm46.4$ \\
    \rowcolor{spkdTint} SPKD & $\mathbf{64.77\pm2.38}$ & $\mathbf{359.7\pm4.0}$ \\
    \midrule
    \multicolumn{3}{@{}l}{\textit{Qwen3-8B}} \\
    NormMatch & 65.36 & 368 \\
    SymLock & 67.42 & 384 \\
    \rowcolor{spkdTint} SPKD & \textbf{67.62} & \textbf{302} \\
    \bottomrule
  \end{tabular}
  \end{minipage}
  \caption{CLINC150 component ablations. Within-run differences over three CLINC150 runs, computed as SPKD minus each comparator, are $+1.44 \pm 0.57$ EM points and $-7.0 \pm 23.9$ invalid answers against w/o Lock, and $+5.58 \pm 5.23$ EM points and $-255.7 \pm 49.3$ invalid answers against SymLock. Bold marks the best metrics per group, and subscripts indicate alternate temperatures.}
  \label{tab:component-ablations}
\end{table}

\textbf{Acquisition versus retention over time.} Figure~\ref{fig:clinc-decomp}c splits SPKD's per-task gain over uniform $T=4$ distillation into the initial gap at first evaluation and subsequent retention changes. On early and middle tasks, most of the total improvement accrues during later training as new intents arrive, whereas the final five tasks are evaluated only at the endpoint and reflect immediate acquisition gains.

\subsection{Interaction with Continual LoRA Updates}
\label{sec:parameter-isolation}

\begin{table}[!htbp]
  \centering
  \renewcommand{\arraystretch}{0.86}
  \small
  \setlength{\tabcolsep}{5.1pt}
  \begin{tabular}{@{}lrrr@{}}
    \toprule
    Method & Standalone & + UniKD & + SPKD \\
    \midrule
    SeqLoRA & 48.73 & 59.51 & \textbf{65.16} \\
    N-LoRA & 31.20 & 49.13 & \textbf{51.16} \\
    O-LoRA & 46.64 & 60.09 & \textbf{67.38} \\
    InfLoRA & 61.78 & 55.40 & \textbf{67.82} \\
    \bottomrule
  \end{tabular}
  \caption{CLINC150 exact match on Qwen2.5-3B. Bold marks the highest score in each row.}
  \label{tab:compatibility}
\end{table}

\begin{table}[!htbp]
  \centering
  \renewcommand{\arraystretch}{0.82}
  \small
  \setlength{\tabcolsep}{4pt}

  \begin{tabular}{l*{2}{r}G*{2}{r}G*{2}{r}G*{2}{r}}
    \toprule
    Method & \multicolumn{2}{c}{\shortstack{Qwen3-8B\\CLINC150}} &  & \multicolumn{2}{c}{\shortstack{Llama-3.2-3B\\TRACE-8}} &  & \multicolumn{2}{c}{\shortstack{T5-base\\Standard CL}} &  & \multicolumn{2}{c}{\shortstack{T5-base\\Long-Seq CL}} \\
\cmidrule(lr){2-3}\cmidrule(lr){5-6}\cmidrule(lr){8-9}\cmidrule(lr){11-12}
     & \multicolumn{1}{c}{EM$\uparrow$} & \multicolumn{1}{c}{Inv$\downarrow$} &  & \multicolumn{1}{c}{OP$\uparrow$} & \multicolumn{1}{c}{BWT$\uparrow$} &  & \multicolumn{1}{c}{EM$\uparrow$} & \multicolumn{1}{c}{Inv$\downarrow$} &  & \multicolumn{1}{c}{EM$\uparrow$} & \multicolumn{1}{c}{Inv$\downarrow$} \\
    \midrule
    SeqLoRA & 66.04 & 396 &  & 53.92 & $-6.34$ &  & 50.39 & 7,117 &  & 54.14 & 5,266 \\
    LwF & 61.71 & 433 &  & 53.54 & $-6.80$ &  & 45.53 & 11,951 &  & 54.40 & 4,746 \\
    O-LoRA & 57.64 & 735 &  & 57.72 & $-1.88$ &  & 61.17 & 2,679 &  & 45.00 & 11,109 \\
    N-LoRA & 31.87 & 1,564 &  & 57.97 & $-1.32$ &  & 52.99 & 4,390 &  & 42.13 & 15,374 \\
    InfLoRA & 60.40 & 524 &  & 55.92 & $-2.73$ &  & 33.78 & 14,188 &  & 52.45 & 7,406 \\
    \midrule
    \multicolumn{12}{l}{\textit{Surrogate prototype distillation (Ours)}} \\
    UniKD & 64.76 & 203 &  & 56.00 & $-4.95$ &  & 62.64 & 1,743 &  & 59.00 & 1,025 \\
    \rowcolor{gray!10} SPKD & 67.62 & 302 &  & 56.50 & $-2.34$ &  & 65.77 & 536 &  & 56.54 & 599 \\
    O-LoRA + UniKD & 62.76 & 224 &  & \textbf{59.74} & $\mathbf{-0.38}$ &  & \textbf{71.28} & 69 &  & \textbf{63.08} & 358 \\
    \rowcolor{gray!10} O-LoRA + SPKD & \textbf{73.22} & \textbf{173} &  & 58.94 & $-0.69$ &  & 68.93 & \textbf{24} &  & 61.05 & \textbf{13} \\
    \bottomrule
  \end{tabular}
  \caption{Transfer across backbone sizes and architectures. Bold marks the highest reported EM, OP, and BWT and the fewest invalid outputs within each benchmark. Llama uses the instruction-tuned backbone and the default TRACE-8 order. On T5-base Standard CL, joint training (MTL) scores 76.58 EM with one invalid output, and SPKD$_2$ scores 55.48 EM with 192 invalid outputs. On T5-base Long-Seq CL, UniKD$_4$ scores 60.52 EM with 878 invalid outputs, and SPKD$_2$ scores 52.65 EM with 192 invalid outputs. Appendices~\ref{app:trace-results} and~\ref{app:standard-detail} give task scores. UniKD is the uniform instantiation of our surrogate prototype distillation framework.}
  \label{tab:cross-architecture}
\end{table}

\textbf{Splitting the distillation objective improves exact match over UniKD across all four continual LoRA update rules}, and its strongest effect directly validates the factor asymmetry in Section~\ref{sec:temperature-linearization} (Table~\ref{tab:compatibility}). Because InfLoRA freezes the input projection $A$ and trains only the amplified output factor $B$, uniform distillation actively harms InfLoRA, pulling exact match down from 61.78\% to 55.40\%. Switching to SPKD under the identical frozen projection reverses that drop and lifts accuracy to a table-leading 67.82\%, a 12.42-point swing tied directly to the sole trainable factor. O-LoRA offers a complementary test by accumulating historical adapters alongside a new residual, where SPKD still adds a clear margin over UniKD and confirms that split supervision helps beyond fixed-projection updates.

\subsection{Scaling and Cross-Architecture Transfer}
\label{sec:cross-architecture}

\textbf{Scaling up and changing architectures reveal both strong gains and predictable limits} (Table~\ref{tab:cross-architecture}). On Qwen3-8B CLINC150, combining O-LoRA with SPKD achieves the highest exact match at 73.22\% alongside the fewest invalid outputs. On T5-base Standard CL, standalone SPKD raises exact match while cutting invalid outputs by 69\% relative to UniKD. By contrast, uniform distillation retains an accuracy edge on T5-base Long-Seq CL and when combined with O-LoRA on Llama-3.2-3B TRACE-8, even though O-LoRA with SPKD still produces the fewest invalid outputs on both T5 streams.

\textbf{These cross-architecture outcomes mirror the offline gradient scaling} in Figure~\ref{fig:temp-matrix}. Unlike Qwen and Gemma, where $T=4$ brings surrogate continuation norms close to unity, T5 already sits at 0.81 of the oracle scale on DBpedia at unit temperature, and Llama shrinks to 0.32 at $T=4$ (Appendix Tables~\ref{tab:continuation-full} and~\ref{tab:cross-family}). Fixed softening therefore under-scales continuation updates precisely in the architectures where UniKD catches up or leads, turning these mixed transfer scores into direct empirical confirmation of our gradient analysis.

\section{Related Work}
\label{sec:related-work}

\paragraph{Input-Free Continual Learning.}
Learning without Forgetting queries the teacher on the examples that supervise the current task \citep{li2018learning}. Generative replay methods reconstruct or synthesize historical inputs \citep{sun2020lamol,sun-etal-2020-distill,huang-etal-2024-mitigating}. SPKD supervises historical output paths on current text or an empty input field, leaving the original inputs out of storage and training.

\paragraph{Sequence and Token-Level Distillation.}
Sequence distillation learns from generated paths \citep{kim-rush-2016-sequence,agarwal2024onpolicy}, while adaptive teaching varies token-level supervision on matched inputs \citep{zhong-etal-2024-revisiting}. SPKD uses total support mass at the first token and softened distributions for the remainder, conditioned on the stored prefix.

\paragraph{Continual LoRA and Factor Asymmetry.}
Curvature, orthogonality, or sparsity constrain parameter updates \citep{kirkpatrick2017overcoming,schwarz2018progress,wang-etal-2023-orthogonal,yang-etal-2025-parameter}. InfLoRA fixes the input projection in directions away from historical features \citep{liang2024inflora}, and studies of LoRA factor asymmetry motivate examining its two factors separately \citep{zhu2024asymmetry,tian2024hydralora}. SPKD changes the distillation target while leaving the adapter update rule fixed.

\section{Conclusion}
\label{sec:conclusion}

Stored outputs allow a frozen teacher to supervise earlier tasks without keeping or synthesizing past inputs, yet input mismatch affects the beginning of an answer and its continuation in fundamentally different ways. By locking valid first-token probability mass at unit temperature and softening the remainder of the path, SPKD preserves the lexical and structural guidance that survives once the original input disappears.

Across four continual learning benchmarks and four backbone families, this split resolves uniform distillation's failures under shared prompts, long classification streams, and fixed-path mixed generation, while delivering its largest reversal on InfLoRA where every update flows through the amplified output factor. Together, these findings establish both which parts of a teacher's output distribution remain transferable without historical inputs and how distillation objectives interact with the structure of continual adapter updates.

\FloatBarrier
\section*{Limitations}

Because our benchmarks place task instructions in the prompt, SPKD splits the objective at the first answer token. When targets begin with a fixed output template, the same design moves the lock to the first content token, while tempered continuation governs subsequent branches whenever valid labels share that opening token.

All main runs fix the continuation temperature at $T=4$ so that no historical inputs are used for hyperparameter selection. As our gradient analysis predicts, this fixed setting shrinks continuation norms below the historical scale on MNLI, trades exact match for lower invalid counts under O-LoRA on T5, and trails the uniform combination in OP under O-LoRA on Llama (Table~\ref{tab:cross-architecture} and Appendix Tables~\ref{tab:continuation-full} and~\ref{tab:cross-family}). Developing an input-free rule that adapts temperature from current examples and stored outputs remains an open direction.

Multi-seed evaluations cover Qwen2.5-3B on CLINC150 and default-order TRACE-8, whereas the fixed-path, lower-weight, and long-stream lock controls use one run per setting. Finally, gradient measurements for Llama use the 8B backbone on classification while continual training uses the 3B backbone on mixed generation, and T5 gradient measurements use DBpedia while continual training covers both classification streams.

\bibliographystyle{plainnat}
\bibliography{st-pkd}

\FloatBarrier
\appendix

\section{Training, Calibration, and Evaluation Details}
\label{app:training-details}

Standard CL reuses the task prompts and test slices from Long-Seq CL \citep{razdaibiedina2023progressive,wang-etal-2023-orthogonal}. Each dataset contributes 7,600 test examples. Sequential learners share the first-task adapter within a comparison. The multitask reference trains jointly on all tasks.

The main results weight UniKD prototypes equally. The token-weighted Qwen2.5-3B CLINC150 checkpoint, which scores 58.27\% EM with 148 invalid outputs, appears only in the constrained-decoding comparison in Table~\ref{tab:constrained-decoding}.

The adapters use rank $r=8$ and $\alpha=32$ on linear attention and feed-forward projections. Qwen2.5-3B and Qwen3-8B use frozen bfloat16 backbones with float32 adapters \citep{qwen2024qwen25,yang2025qwen3}. T5-base uses float32 \citep{raffel2020t5}. We reset AdamW \citep{loshchilov2019decoupled} at each task and use learning rate $10^{-4}$, coefficients $\beta=(0.9,0.999)$, weight decay 0.01, batch size 16, and global gradient clipping at 1. CLINC150 runs 500 steps with 150 steps of linear warmup. Both task-conditioned streams run 600 steps with 500 steps of linear warmup. Greedy decoding uses beam size 1, at most 11 new tokens, and natural EOS. Matched Long-Seq CL gives UniKD and SPKD the full historical instructions and options.

Second-task validation selects the sparsity weight $\lambda_{\text{sp}}=3\times10^{-6}$ for N-LoRA and its two distillation variants. N-LoRA penalizes the entries of the current scaled update by their absolute values across projections and freezes prior updates. InfLoRA retains 97\% feature energy from 64 evenly spaced examples per task, using one middle valid token per example at each adapted layer.

\section{Benchmark and Method Specifications}
\label{app:protocol-tables}

The task sequences in Table~\ref{tab:protocol-streams} fix what each learner sees before evaluation. Tables~\ref{tab:protocol-training} and~\ref{tab:protocol-methods} give the training settings. Table~\ref{tab:protocol-intents} lists the exact CLINC150 splits, and Table~\ref{tab:protocol-trace} gives the scoring rule and decoding limit for each TRACE-8 task.

\begingroup
\edef\previousprotocolcount{\number\value{table}}
\setcounter{table}{0}
\renewcommand{\thetable}{B.\arabic{table}}
\renewcommand{\theHtable}{protocol.\arabic{table}}

\begin{table}[!htbp]
  \centering\footnotesize
  \setlength{\tabcolsep}{2pt}
  \begin{tabular}{@{}>{\raggedright\arraybackslash}p{.18\columnwidth} >{\raggedright\arraybackslash}p{.64\columnwidth}@{}}
    \toprule
    Benchmark & Tasks in training order \\
    \midrule
    Standard CL & AG News, DBpedia, Yahoo, Yelp, Amazon. \\
    \addlinespace
    Long-Seq CL & MNLI, CB, WiC, COPA, QQP, BoolQ, RTE, IMDb, Yelp, Amazon, SST-2, DBpedia, AG News, MultiRC, Yahoo. \\
    \addlinespace
    CLINC150 & Fifteen groups of ten intents in each order (Table~\ref{tab:protocol-intents}). \\
    \addlinespace
    TRACE-8, default & C-STANCE, FOMC, MeetingBank, Py150, ScienceQA, NumGLUE-cm, NumGLUE-ds, 20Minuten. \\
    \addlinespace
    TRACE-8, reverse & 20Minuten, NumGLUE-ds, NumGLUE-cm, ScienceQA, Py150, MeetingBank, FOMC, C-STANCE. \\
    \bottomrule
  \end{tabular}
  \caption{Task sequences.}
  \label{tab:protocol-streams}
\end{table}

\begin{table}[!htbp]
  \centering\footnotesize
  \setlength{\tabcolsep}{4pt}
  \begin{tabular}{@{}lrrrr@{}}
    \toprule
    & Standard & Long-Seq & CLINC150 & TRACE-8 \\
    \midrule
    Test examples    & 38,000 & 69,844 & 4,500 & 7,794 \\
    Updates per task & 600 & 600 & 500 & $63E$ \\
    Warmup steps     & 500 & 500 & 150 & 150 \\
    Examples per pass & 4 & 4 & 4 & 2 \\
    Accumulation     & 4 & 4 & 4 & 8 \\
    \bottomrule
  \end{tabular}
  \caption{Qwen2.5-3B training and evaluation settings. Each update uses 16 examples. On TRACE-8, $E$ denotes the task's epoch count in Table~\ref{tab:protocol-trace}. CLINC150 repeats use training seeds 53, 2027, and 1024. Its two class orders use split seeds 53 and 101 with training seed 53. Default-order TRACE-8 repeats use seeds 53, 2027, and 2029. Reverse TRACE-8 uses 2027.}
  \label{tab:protocol-training}
\end{table}

\begin{table}[!htbp]
  \centering\footnotesize
  \setlength{\tabcolsep}{2pt}
  \begin{tabular}{@{}>{\raggedright\arraybackslash}p{.18\columnwidth} >{\raggedright\arraybackslash}p{.64\columnwidth}@{}}
    \toprule
    Method & Training rule \\
    \midrule
    SeqLoRA & Reuse one adapter across tasks. \\
    O-LoRA & Penalize adapter overlap. TRACE-8 uses a squared orthogonality penalty. \\
    N-LoRA & Apply a sparsity weight of $3\times10^{-6}$ across benchmarks. Regularize only the current update. \\
    LwF & Distill on current inputs at unit temperature. TRACE-8 uses weight 0.10. \\
    InfLoRA & Fix the down-projection $A$ in directions orthogonal to historical input features. Learn only the output factor $B$. \\

    UniKD & Distill every prototype position, including EOS. \\
    SPKD & Protect valid first-token mass and distill the softened continuation with $T^2$ scaling. \\
    \bottomrule
  \end{tabular}
  \caption{Matched UniKD and SPKD share weights and sampling budgets. Weights are 0.10 for classification and 0.50 for TRACE-8, or 0.25 and 0.50 with O-LoRA. SPKD uses $T=4$, $p=0.90$, and $M=32$. DKD uses $T=4$ and weights of 1 and 2 at the first token, with the SPKD continuation.}
  \label{tab:protocol-methods}
\end{table}

\begin{table}[!htbp]
  \centering\fontsize{8.2pt}{9.6pt}\selectfont
  \setlength{\tabcolsep}{2pt}
  \renewcommand{\arraystretch}{1.0}
  \begin{tabular}{@{}r *{2}{>{\raggedright\arraybackslash}p{.465\textwidth}}@{}}
    \toprule
    Stage & Order A & Order B \\
    \midrule
    1 & \texttt{cancel reservation}, \texttt{tell joke}, \texttt{account blocked}, \texttt{time}, \texttt{yes}, \texttt{directions}, \texttt{confirm reservation}, \texttt{new card}, \texttt{uber}, \texttt{order} & \texttt{reminder}, \texttt{no}, \texttt{uber}, \texttt{transactions}, \texttt{change accent}, \texttt{timezone}, \texttt{timer}, \texttt{distance}, \texttt{shopping list}, \texttt{maybe} \\
    2 & \texttt{what are your hobbies}, \texttt{are you a bot}, \texttt{next holiday}, \texttt{timer}, \texttt{measurement conversion}, \texttt{freeze account}, \texttt{routing}, \texttt{thank you}, \texttt{definition}, \texttt{vaccines} & \texttt{schedule maintenance}, \texttt{cancel}, \texttt{damaged card}, \texttt{w2}, \texttt{car rental}, \texttt{change volume}, \texttt{cancel reservation}, \texttt{replacement card duration}, \texttt{calendar update}, \texttt{current location} \\
    3 & \texttt{meal suggestion}, \texttt{pay bill}, \texttt{change accent}, \texttt{alarm}, \texttt{income}, \texttt{order checks}, \texttt{accept reservations}, \texttt{application status}, \texttt{distance}, \texttt{nutrition info} & \texttt{transfer}, \texttt{recipe}, \texttt{weather}, \texttt{tire pressure}, \texttt{pto request}, \texttt{meeting schedule}, \texttt{where are you from}, \texttt{jump start}, \texttt{pto balance}, \texttt{balance} \\
    4 & \texttt{where are you from}, \texttt{pin change}, \texttt{car rental}, \texttt{gas type}, \texttt{oil change when}, \texttt{change ai name}, \texttt{spending history}, \texttt{calendar update}, \texttt{smart home}, \texttt{pto request status} & \texttt{play music}, \texttt{restaurant suggestion}, \texttt{international visa}, \texttt{application status}, \texttt{min payment}, \texttt{change user name}, \texttt{next holiday}, \texttt{nutrition info}, \texttt{rewards balance}, \texttt{are you a bot} \\
    5 & \texttt{interest rate}, \texttt{rollover 401k}, \texttt{rewards balance}, \texttt{exchange rate}, \texttt{pto request}, \texttt{reminder update}, \texttt{restaurant suggestion}, \texttt{cancel}, \texttt{last maintenance}, \texttt{reminder} & \texttt{next song}, \texttt{insurance}, \texttt{share location}, \texttt{whisper mode}, \texttt{calculator}, \texttt{insurance change}, \texttt{lost luggage}, \texttt{expiration date}, \texttt{restaurant reviews}, \texttt{spending history} \\
    6 & \texttt{update playlist}, \texttt{tire pressure}, \texttt{min payment}, \texttt{bill due}, \texttt{oil change how}, \texttt{transactions}, \texttt{translate}, \texttt{mpg}, \texttt{pto used}, \texttt{cook time} & \texttt{what is your name}, \texttt{measurement conversion}, \texttt{freeze account}, \texttt{flip coin}, \texttt{bill balance}, \texttt{how old are you}, \texttt{repeat}, \texttt{credit limit}, \texttt{what are your hobbies}, \texttt{pto request status} \\
    7 & \texttt{roll dice}, \texttt{gas}, \texttt{w2}, \texttt{do you have pets}, \texttt{no}, \texttt{jump start}, \texttt{change language}, \texttt{repeat}, \texttt{plug type}, \texttt{user name} & \texttt{rollover 401k}, \texttt{translate}, \texttt{directions}, \texttt{order status}, \texttt{oil change how}, \texttt{book hotel}, \texttt{report fraud}, \texttt{meal suggestion}, \texttt{order}, \texttt{exchange rate} \\
    8 & \texttt{credit limit}, \texttt{international fees}, \texttt{change user name}, \texttt{fun fact}, \texttt{what is your name}, \texttt{meaning of life}, \texttt{change volume}, \texttt{change speed}, \texttt{redeem rewards}, \texttt{improve credit score} & \texttt{travel suggestion}, \texttt{last maintenance}, \texttt{change ai name}, \texttt{international fees}, \texttt{user name}, \texttt{schedule meeting}, \texttt{report lost card}, \texttt{update playlist}, \texttt{tell joke}, \texttt{direct deposit} \\
    9 & \texttt{schedule maintenance}, \texttt{taxes}, \texttt{credit score}, \texttt{who do you work for}, \texttt{find phone}, \texttt{share location}, \texttt{transfer}, \texttt{report fraud}, \texttt{restaurant reservation}, \texttt{travel suggestion} & \texttt{change speed}, \texttt{taxes}, \texttt{apr}, \texttt{carry on}, \texttt{mpg}, \texttt{date}, \texttt{account blocked}, \texttt{fun fact}, \texttt{gas}, \texttt{alarm} \\
    10 & \texttt{shopping list}, \texttt{apr}, \texttt{book hotel}, \texttt{card declined}, \texttt{restaurant reviews}, \texttt{next song}, \texttt{todo list}, \texttt{credit limit change}, \texttt{international visa}, \texttt{whisper mode} & \texttt{food last}, \texttt{what song}, \texttt{meaning of life}, \texttt{spelling}, \texttt{sync device}, \texttt{accept reservations}, \texttt{improve credit score}, \texttt{routing}, \texttt{reminder update}, \texttt{time} \\
    11 & \texttt{insurance}, \texttt{balance}, \texttt{tire change}, \texttt{spelling}, \texttt{report lost card}, \texttt{text}, \texttt{current location}, \texttt{ingredients list}, \texttt{goodbye}, \texttt{how old are you} & \texttt{book flight}, \texttt{todo list update}, \texttt{credit limit change}, \texttt{gas type}, \texttt{todo list}, \texttt{greeting}, \texttt{definition}, \texttt{pin change}, \texttt{flight status}, \texttt{plug type} \\
    12 & \texttt{meeting schedule}, \texttt{play music}, \texttt{reset settings}, \texttt{calculator}, \texttt{carry on}, \texttt{todo list update}, \texttt{flight status}, \texttt{what can i ask you}, \texttt{how busy}, \texttt{payday} & \texttt{oil change when}, \texttt{roll dice}, \texttt{pay bill}, \texttt{calories}, \texttt{cook time}, \texttt{do you have pets}, \texttt{interest rate}, \texttt{ingredient substitution}, \texttt{bill due}, \texttt{confirm reservation} \\
    13 & \texttt{make call}, \texttt{expiration date}, \texttt{schedule meeting}, \texttt{order status}, \texttt{replacement card duration}, \texttt{lost luggage}, \texttt{food last}, \texttt{direct deposit}, \texttt{damaged card}, \texttt{travel alert} & \texttt{who do you work for}, \texttt{how busy}, \texttt{restaurant reservation}, \texttt{order checks}, \texttt{credit score}, \texttt{travel alert}, \texttt{reset settings}, \texttt{thank you}, \texttt{travel notification}, \texttt{redeem rewards} \\
    14 & \texttt{greeting}, \texttt{shopping list update}, \texttt{insurance change}, \texttt{what song}, \texttt{calendar}, \texttt{weather}, \texttt{calories}, \texttt{maybe}, \texttt{date}, \texttt{pto balance} & \texttt{smart home}, \texttt{change language}, \texttt{find phone}, \texttt{yes}, \texttt{make call}, \texttt{card declined}, \texttt{shopping list update}, \texttt{payday}, \texttt{what can i ask you}, \texttt{tire change} \\
    15 & \texttt{flip coin}, \texttt{book flight}, \texttt{bill balance}, \texttt{who made you}, \texttt{recipe}, \texttt{travel notification}, \texttt{timezone}, \texttt{traffic}, \texttt{sync device}, \texttt{ingredient substitution} & \texttt{new card}, \texttt{ingredients list}, \texttt{income}, \texttt{traffic}, \texttt{calendar}, \texttt{text}, \texttt{pto used}, \texttt{vaccines}, \texttt{goodbye}, \texttt{who made you} \\
    \bottomrule
  \end{tabular}
  \caption{CLINC150 intents introduced at each training stage. Names follow the benchmark with underscores rendered as spaces. Both class orders use the same 150 intents, with 100 training and 30 test examples per intent.}
  \label{tab:protocol-intents}
\end{table}

\FloatBarrier
\noindent\begin{minipage}{\linewidth}
  \centering\small
  \setlength{\tabcolsep}{6pt}
  \begin{tabular}{@{}lrrrl@{}}
    \toprule
    Task & Test examples & Training epochs & Max.\ new tokens & Evaluation metric \\
    \midrule
    C-STANCE & 2,000 & 5 & 16 & Accuracy \\
    FOMC & 496 & 3 & 16 & Accuracy \\
    MeetingBank & 692 & 7 & 256 & ROUGE-L \\
    Py150 & 2,000 & 5 & 128 & Normalized edit similarity \\
    ScienceQA & 2,000 & 3 & 32 & First-character accuracy \\
    NumGLUE-cm & 81 & 5 & 32 & Numeric answer accuracy \\
    NumGLUE-ds & 325 & 5 & 32 & Numeric answer accuracy \\
    20Minuten & 200 & 7 & 192 & SARI \\
    \bottomrule
  \end{tabular}
  \captionsetup{hypcap=false}
  \captionof{table}{TRACE-8 evaluation. Each task supplies 1,000 training examples. The two sequences share test examples, gold answers, scoring rules, and greedy decoding limits. ScienceQA uses the first answer character for accuracy and synthetic output paths for distillation.}
  \label{tab:protocol-trace}
\end{minipage}\par
\setcounter{table}{\previousprotocolcount}
\endgroup

\section{Complete Classification Results}
\label{app:experiment-details}
\label{app:per-task}

\subsection{Main Classification Comparisons}

\begin{figure}[!htbp]
  \centering
  \includegraphics[width=\textwidth]{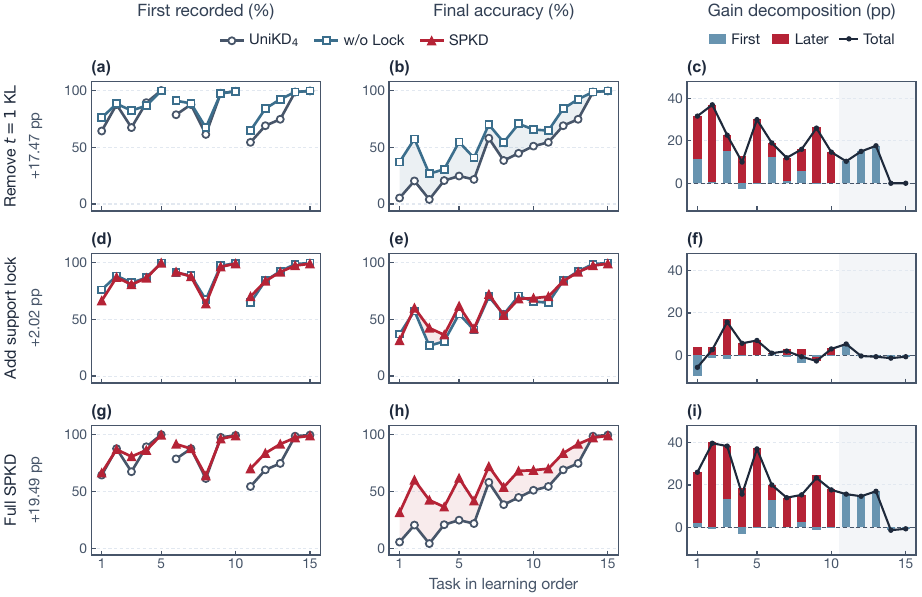}
  \caption{Decomposition of SPKD gains by task on Qwen2.5-3B CLINC150 with 300 test examples per task. The rows compare removing first-token KL for a gain of 17.47 pp, adding the one-sided support lock for 2.02 pp, and combining both changes for 19.49 pp, raising final strict exact match from 45.67\% for $\mathrm{UniKD}_{4}$ to 63.13\% for w/o Lock and 65.16\% for SPKD. The columns show accuracy at first evaluation, accuracy after task 15, and the gain split into the initial gap labeled First, the subsequent change labeled Later, and their sum labeled Total. Shading marks tasks 11 to 15, which are first evaluated at the final checkpoint.}
  \label{fig:clinc-causal-grid}
\end{figure}

\begin{table}[!htbp]
  \centering
  \footnotesize
  \setlength{\tabcolsep}{3pt}
  \textbf{A. Qwen2.5-3B}\par\smallskip
\begin{tabular}{@{}lrrrrrrrr@{}}
    \toprule
    Task & $N$ & \multicolumn{2}{c}{SPKD} & \multicolumn{2}{c}{LwF} & \multicolumn{2}{c}{UniKD} & $\Delta$EM \\
\cmidrule(lr){3-4}\cmidrule(lr){5-6}\cmidrule(lr){7-8}
     &  & \multicolumn{1}{c}{EM$\uparrow$} & \multicolumn{1}{c}{Inv$\downarrow$} & \multicolumn{1}{c}{EM$\uparrow$} & \multicolumn{1}{c}{Inv$\downarrow$} & \multicolumn{1}{c}{EM$\uparrow$} & \multicolumn{1}{c}{Inv$\downarrow$} &  \\
    \midrule
    MNLI & 7,469 & \textbf{79.50} & 0 & 68.56 & 0 & 51.83 & 0 & +10.94 \\
    CB & 56 & 82.14 & 0 & \textbf{83.93} & 0 & 8.93 & 0 & -1.79 \\
    WiC & 638 & \textbf{66.77} & 0 & 61.13 & 0 & 52.82 & 0 & +5.64 \\
    COPA & 100 & 93.00 & 0 & \textbf{95.00} & 0 & 93.00 & 0 & -2.00 \\
    QQP & 7,599 & 82.83 & 0 & \textbf{83.26} & 0 & 75.52 & 0 & -0.43 \\
    BoolQ & 3,270 & 72.32 & 0 & \textbf{74.50} & 0 & 70.76 & 0 & -2.18 \\
    RTE & 277 & 84.84 & 0 & \textbf{85.20} & 0 & 47.29 & 0 & -0.36 \\
    IMDb & 7,576 & \textbf{95.92} & \textbf{0} & 95.67 & 1 & 95.47 & \textbf{0} & +0.25 \\
    Yelp & 7,600 & \textbf{65.91} & 0 & 65.83 & 0 & 61.26 & 0 & +0.08 \\
    Amazon & 7,600 & 61.87 & 0 & \textbf{62.21} & 0 & 59.03 & 0 & -0.34 \\
    SST-2 & 872 & 93.92 & 0 & \textbf{94.95} & 0 & 93.81 & 0 & -1.03 \\
    DBpedia & 7,600 & 92.30 & \textbf{0} & \textbf{97.91} & 1 & 94.36 & \textbf{0} & -5.61 \\
    AG News & 7,600 & 88.26 & \textbf{17} & 88.32 & 181 & \textbf{89.41} & 27 & -0.06 \\
    MultiRC & 3,987 & 84.75 & 0 & \textbf{85.38} & 0 & 84.55 & 0 & -0.63 \\
    Yahoo & 7,600 & 74.75 & 0 & \textbf{74.82} & 0 & 74.43 & 0 & -0.07 \\
    \midrule
    Macro EM and total Inv & 69,844 & \textbf{81.27} & \textbf{17} & 81.11 & 183 & 70.16 & 27 & +0.16 \\
    \bottomrule
  \end{tabular}
  \par\medskip
  \textbf{B. T5-base}\par\smallskip
\begin{tabular}{@{}lrrrrrrrr@{}}
    \toprule
    Task & $N$ & \multicolumn{2}{c}{SPKD} & \multicolumn{2}{c}{LwF} & \multicolumn{2}{c}{UniKD} & $\Delta$EM \\
\cmidrule(lr){3-4}\cmidrule(lr){5-6}\cmidrule(lr){7-8}
     &  & \multicolumn{1}{c}{EM$\uparrow$} & \multicolumn{1}{c}{Inv$\downarrow$} & \multicolumn{1}{c}{EM$\uparrow$} & \multicolumn{1}{c}{Inv$\downarrow$} & \multicolumn{1}{c}{EM$\uparrow$} & \multicolumn{1}{c}{Inv$\downarrow$} &  \\
    \midrule
    MNLI & 7,469 & \textbf{32.60} & 0 & \textbf{32.60} & 0 & 32.00 & 0 & +0.00 \\
    CB & 56 & 50.00 & 0 & 50.00 & 0 & \textbf{58.93} & 0 & +0.00 \\
    WiC & 638 & 50.00 & 0 & 50.00 & 0 & 50.00 & 0 & +0.00 \\
    COPA & 100 & 55.00 & \textbf{0} & \textbf{57.00} & \textbf{0} & 20.00 & 69 & -2.00 \\
    QQP & 7,599 & \textbf{64.10} & 0 & 58.35 & 0 & 37.95 & 0 & +5.75 \\
    BoolQ & 3,270 & 39.69 & 0 & 62.14 & 0 & \textbf{62.23} & 0 & -22.45 \\
    RTE & 277 & 47.29 & 0 & 47.29 & 0 & \textbf{52.71} & 0 & +0.00 \\
    IMDb & 7,576 & 86.10 & 0 & 79.42 & 0 & \textbf{91.90} & 0 & +6.68 \\
    Yelp & 7,600 & 35.84 & 0 & 23.64 & 0 & \textbf{49.49} & 0 & +12.20 \\
    Amazon & 7,600 & 38.26 & \textbf{0} & 26.26 & 1 & \textbf{47.41} & \textbf{0} & +12.00 \\
    SST-2 & 872 & 85.78 & 0 & 78.33 & 0 & \textbf{90.48} & 0 & +7.45 \\
    DBpedia & 7,600 & 62.95 & \textbf{586} & 39.01 & 4,475 & \textbf{75.61} & 947 & +23.93 \\
    AG News & 7,600 & 68.01 & 7 & 80.18 & 268 & \textbf{86.46} & \textbf{6} & -12.17 \\
    MultiRC & 3,987 & \textbf{63.46} & 0 & 60.65 & 0 & 61.80 & 0 & +2.81 \\
    Yahoo & 7,600 & 68.95 & 6 & \textbf{71.18} & \textbf{2} & 68.08 & 3 & -2.24 \\
    \midrule
    Macro EM and total Inv & 69,844 & 56.54 & \textbf{599} & 54.40 & 4,746 & \textbf{59.00} & 1,025 & +2.13 \\
    \bottomrule
  \end{tabular}
  \caption{Per-task strict exact match and invalid counts after the final task on \longbenchmark{}. UniKD uses matching historical instructions and options. Across 69,844 examples, bold marks the highest EM and fewest invalid outputs within each task and backbone. Metrics equal for all methods use plain type. The EM difference compares SPKD with LwF in percentage points.}
  \label{tab:per-task-results}
\end{table}

\begin{table}[!htbp]
  \centering
  \footnotesize
  \setlength{\tabcolsep}{2.5pt}
  \begin{minipage}[t]{.43\textwidth}
  \centering
  \textbf{A. CLINC150}\par\smallskip

  \begin{tabular}{l*{2}{r}G*{2}{r}}
    \toprule
    Method & \multicolumn{2}{c}{Qwen2.5-3B} &  & \multicolumn{2}{c}{Qwen3-8B} \\
\cmidrule(lr){2-3}\cmidrule(lr){5-6}
     & \multicolumn{1}{c}{EM$\uparrow$} & \multicolumn{1}{c}{Inv$\downarrow$} &  & \multicolumn{1}{c}{EM$\uparrow$} & \multicolumn{1}{c}{Inv$\downarrow$} \\
    \midrule
    SeqLoRA & 48.73 & 369 &  & 66.04 & 396 \\
    LwF & 53.91 & 394 &  & 61.71 & 433 \\
    N-LoRA & 31.20 & 1,300 &  & 31.87 & 1,564 \\
    InfLoRA & 61.78 & 442 &  & 60.40 & 524 \\
    LwF$_4$ & 42.42 & 342 &  & 51.36 & 512 \\
    UniKD & 59.51 & \textbf{135} &  & 64.76 & 203 \\
    \rowcolor{spkdTint} SPKD & 65.16 & 359 &  & 67.62 & 302 \\

    O-LoRA & 46.64 & 765 &  & 57.64 & 735 \\
    O-LoRA + UniKD & 60.09 & 233 &  & 62.76 & 224 \\
    \rowcolor{spkdTint} O-LoRA + SPKD & \textbf{67.38} & 428 &  & \textbf{73.22} & \textbf{173} \\
    \bottomrule
  \end{tabular}
  \par\smallskip

  \begin{tabular}{l*{2}{r}}
    \multicolumn{3}{@{}l}{\textit{Additional Qwen2.5-3B results}} \\
    \midrule
    Method & EM$\uparrow$ & Inv$\downarrow$ \\
    \midrule
    UniKD$_4$ & 45.67 & 452 \\
    Joint training (MTL) & 97.29 & 16 \\
    \bottomrule
  \end{tabular}
  \end{minipage}\hspace{1.1em}
  \begin{minipage}[t]{.43\textwidth}
  \centering
  \textbf{B. Long-Seq CL}\par\smallskip

  \begin{tabular}{l*{2}{r}G*{2}{r}}
    \toprule
    Method & \multicolumn{2}{c}{Qwen2.5-3B} &  & \multicolumn{2}{c}{T5-base} \\
\cmidrule(lr){2-3}\cmidrule(lr){5-6}
     & \multicolumn{1}{c}{EM$\uparrow$} & \multicolumn{1}{c}{Inv$\downarrow$} &  & \multicolumn{1}{c}{EM$\uparrow$} & \multicolumn{1}{c}{Inv$\downarrow$} \\
    \midrule
    SeqLoRA & 80.50 & 127 &  & 54.14 & 5,266 \\
    LwF & 81.11 & 183 &  & 54.40 & 4,746 \\
    N-LoRA & 80.45 & 22 &  & 42.13 & 15,374 \\
    InfLoRA & 78.58 & 479 &  & 52.45 & 7,406 \\
    UniKD & 70.16 & 27 &  & 59.00 & 1,025 \\
    UniKD$_4$ & 77.98 & 58 &  & 60.52 & 878 \\
    \rowcolor{spkdTint} SPKD & 81.27 & 17 &  & 56.54 & 599 \\

    O-LoRA & 80.43 & 120 &  & 45.00 & 11,109 \\
    O-LoRA + UniKD & 77.25 & \textbf{12} &  & \textbf{63.08} & 358 \\
    \rowcolor{spkdTint} O-LoRA + SPKD & \textbf{81.83} & 17 &  & 61.05 & \textbf{13} \\
    \bottomrule
  \end{tabular}
  \end{minipage}
  \par\medskip
  \textbf{C. Compatibility on Qwen2.5-3B CLINC150}\par\smallskip
  \begin{minipage}{.84\textwidth}
  \centering

  \begin{tabular}{l*{2}{r}G*{2}{r}G*{2}{r}}
    \toprule
    Method & \multicolumn{2}{c}{Standalone} &  & \multicolumn{2}{c}{+ UniKD} &  & \multicolumn{2}{c}{+ SPKD} \\
\cmidrule(lr){2-3}\cmidrule(lr){5-6}\cmidrule(lr){8-9}
     & \multicolumn{1}{c}{EM$\uparrow$} & \multicolumn{1}{c}{Inv$\downarrow$} &  & \multicolumn{1}{c}{EM$\uparrow$} & \multicolumn{1}{c}{Inv$\downarrow$} &  & \multicolumn{1}{c}{EM$\uparrow$} & \multicolumn{1}{c}{Inv$\downarrow$} \\
    \midrule
    SeqLoRA & 48.73 & \textbf{369} &  & 59.51 & \textbf{135} &  & 65.16 & 359 \\
    N-LoRA & 31.20 & 1,300 &  & 49.13 & 618 &  & 51.16 & 755 \\
    O-LoRA & 46.64 & 765 &  & \textbf{60.09} & 233 &  & 67.38 & 428 \\
    InfLoRA & \textbf{61.78} & 442 &  & 55.40 & 141 &  & \textbf{67.82} & \textbf{270} \\
    \bottomrule
  \end{tabular}
  \end{minipage}
  \caption{Final strict exact match and invalid counts. Bold marks the highest EM and fewest invalid outputs within each panel or comparison column. Joint training serves as a reference. UniKD uses the same prompts and prototype weights as SPKD.}
  \label{tab:classification-full}
\end{table}

Tables~\ref{tab:per-task-results} and~\ref{tab:classification-full} report per-task scores and the full baseline comparisons, while Figure~\ref{fig:clinc-causal-grid} shows how the first-token objective affects acquisition and retention. On Long-Seq CL, UniKD nearly always generates the same valid label on CB and WiC. The invalid count therefore misses a collapse in class preference.

\subsection{Full Ablations}

\begin{table}[!htbp]
  \centering
  \small
  \begin{tabular}{llrr}
    \toprule
    Benchmark & Variant & Exact Match, \% & Invalid \\
    \midrule
    Qwen2.5-3B CLINC150 & SeqLoRA & 48.73 & 369 \\
     & UniKD & 59.51 & \textbf{135} \\
     & UniKD$_4$ & 45.67 & 452 \\
     & DKD & 45.20 & 467 \\
     & w/o Cont. & 49.98 & 593 \\
     & w/o Lock$_1$ & 61.02 & 302 \\
     & w/o Lock & 63.13 & 361 \\
     & SymLock & 57.44 & 658 \\
     \rowcolor{spkdTint} & SPKD$_2$ & 61.47 & 444 \\
     \rowcolor{spkdTint} & SPKD & \textbf{65.16} & 359 \\
    \addlinespace
    Qwen2.5-3B CLINC150 (Run 2) & w/o Lock & 60.80 & \textbf{350} \\
     & SymLock & \textbf{62.60} & 566 \\
     \rowcolor{spkdTint} & SPKD & 62.22 & 364 \\
    \addlinespace
    Qwen2.5-3B CLINC150 (Run 3) & w/o Lock & 66.04 & 389 \\
     & SymLock & 57.53 & 622 \\
     \rowcolor{spkdTint} & SPKD & \textbf{66.93} & \textbf{356} \\
    \addlinespace
    Qwen3-8B CLINC150 & UniKD & 64.76 & \textbf{203} \\
     & w/o Lock$_1$ & 64.56 & 274 \\
     & NormMatch & 65.36 & 368 \\
     & SymLock & 67.42 & 384 \\
     \rowcolor{spkdTint} & SPKD & \textbf{67.62} & 302 \\
    \addlinespace
    Long-Seq CL, Qwen2.5-3B & UniKD & 70.16 & \textbf{27} \\
     & UniKD$_4$ & \textbf{77.98} & 58 \\
    \addlinespace
    Standard CL, T5-base & SeqLoRA & 50.39 & 7,117 \\
     & LwF & 45.53 & 11,951 \\
     & UniKD & 62.64 & 1,743 \\
     \rowcolor{spkdTint} & SPKD & \textbf{65.77} & 536 \\
     \rowcolor{spkdTint} & SPKD$_2$ & 55.48 & \textbf{192} \\
    \addlinespace
    Long-Seq CL, T5-base & UniKD & 59.00 & 1,025 \\
     & UniKD$_4$ & \textbf{60.52} & 878 \\
     \rowcolor{spkdTint} & SPKD & 56.54 & 599 \\
     \rowcolor{spkdTint} & SPKD$_2$ & 52.65 & \textbf{192} \\
    \bottomrule
  \end{tabular}
  \caption{Component and temperature ablations. On Long-Seq CL, UniKD and UniKD$_4$ use the same historical instructions and options as SPKD. For Qwen3-8B, exact match on labels of three to seven tokens for w/o Lock$_1$, NormMatch, and SPKD is 42.27\%, 56.67\%, and 52.13\%, respectively, with 317, 425, and 391 correct answers out of 750.}
  \label{tab:component-ablations-full}
\end{table}

Table~\ref{tab:component-ablations-full} separates first-token and continuation effects. The Qwen3-8B breakdown distinguishes labels of one or two tokens from those of three to seven, excluding EOS from label length. On Qwen2.5-3B, the joint gain exceeds the sum of the two isolated gains by 0.78 points. On Qwen3-8B, NormMatch reduces the distillation weight to match the continuation gradient scale at unit temperature. It improves long-label accuracy but loses more short-label predictions than SPKD.

\subsection{Retention Across Class Orders}

Table~\ref{tab:class-ordering} reports the four methods evaluated in both orders.

\begin{table}[htbp]
  \centering
  \footnotesize
  \setlength{\tabcolsep}{2.5pt}
  \begin{tabular}{lrrrr}
    \toprule
    Method & Order A & Order B & Mean & Inv (B) \\
    \midrule
    SeqLoRA & 48.73 & 54.27 & 51.50 & 510 \\
    LwF & 53.91 & 57.02 & 55.47 & 581 \\
    w/o Lock$_1$ & 61.02 & 61.56 & 61.29 & \textbf{234} \\
    \rowcolor{spkdTint} SPKD & \textbf{65.16} & \textbf{65.62} & \textbf{65.39} & 327 \\
    \bottomrule
  \end{tabular}
  \caption{Final strict exact match in percent across two CLINC150 class orderings on Qwen2.5-3B. The last column reports invalid outputs for Order B.}
  \label{tab:class-ordering}
\end{table}

For the early and middle groups, Table~\ref{tab:retention-by-task} measures decline from the first available evaluation of each group to the final checkpoint.

\begin{table}[!htbp]
  \centering
  \setlength{\tabcolsep}{5pt}
  \small
  \begin{tabular}{llrrrr}
    \toprule
    Model & Method & Early decline & Middle decline & Valid but wrong & Invalid \\
    \midrule
    Qwen2.5-3B & SeqLoRA & $-47.60$ & $-42.73$ & 1,938 & 369 \\
     & LwF & $-59.60$ & $-31.40$ & 1,680 & 394 \\
     & w/o Lock$_1$ & $-43.47$ & $-31.80$ & 1,452 & \textbf{302} \\
     & O-LoRA & $-43.87$ & $-44.13$ & 1,636 & 765 \\
     \rowcolor{spkdTint} & SPKD & $\mathbf{-37.67}$ & $\mathbf{-26.87}$ & \textbf{1,209} & 359 \\
    \bottomrule
  \end{tabular}
  \par\medskip
  \textbf{Qwen3-8B, labels of three to seven tokens}\par\smallskip
\begin{minipage}{.84\textwidth}\centering

  \begin{tabular}{l*{1}{r}G*{1}{r}G*{2}{r}}
    \toprule
    Method & \multicolumn{1}{c}{Early (240)} &  & \multicolumn{1}{c}{Middle (270)} &  & \multicolumn{2}{c}{Overall (750)} \\
\cmidrule(lr){2-2}\cmidrule(lr){4-4}\cmidrule(lr){6-7}
     & \multicolumn{1}{c}{Correct} &  & \multicolumn{1}{c}{Correct} &  & \multicolumn{1}{c}{Correct} & \multicolumn{1}{c}{EM$\uparrow$} \\
    \midrule
    SeqLoRA & 45 &  & 98 &  & 306 & 40.80\% \\
    \rowcolor{spkdTint} SPKD & 80 &  & \textbf{154} &  & 391 & 52.13\% \\
    NormMatch & \textbf{89} &  & 138 &  & \textbf{425} & \textbf{56.67}\% \\
    \bottomrule
  \end{tabular}
\end{minipage}
  \caption{CLINC150 retention across early, middle, and late tasks. Declines in percentage points are the final accuracy minus accuracy after tasks five and ten for the early and middle tasks. Each group contains 1,500 examples. The last two columns in the upper panel split errors over the 4,500 final examples. The lower panel reports final correct counts for long labels.}
  \label{tab:retention-by-task}
\end{table}

The late cohort has 240 long-label examples in the 8B comparison and first appears at the final checkpoint.

\subsection{Continual Adapter Comparisons}

Panel~C of Table~\ref{tab:classification-full} reports the four adapter update mechanisms under a shared prompt. O-LoRA starts each task with the teacher's accumulated updates and a zero residual.

\begingroup
\edef\preverrorcount{\number\value{table}}
\setcounter{table}{0}
\renewcommand{\thetable}{C.\arabic{table}}
\renewcommand{\theHtable}{appendixC.\arabic{table}}

\begin{table}[!htbp]
  \centering
  \footnotesize
  \setlength{\tabcolsep}{3.5pt}
\begin{minipage}[t]{.43\textwidth}
  \centering
  \textbf{Qwen2.5-3B}\par\smallskip
  \begin{tabular}{@{}lrrrr@{}}
    \toprule
    & \multicolumn{2}{c}{Greedy} & Trie & \\
    \cmidrule(lr){2-3}
    Method & EM & Inv & EM & $\Delta$ EM \\
    \midrule
    UniKD (tok) & 58.27 & \textbf{148} & 58.40 & $+0.13$ \\
    SPKD & 65.16 & 359 & 66.71 & $+1.56$ \\
    O-LoRA + UniKD & 60.09 & 233 & 60.31 & $+0.22$ \\
    O-LoRA + SPKD & \textbf{67.38} & 428 & \textbf{68.64} & $+1.27$ \\
    \bottomrule
  \end{tabular}
  \end{minipage}\hspace{1.1em}
\begin{minipage}[t]{.43\textwidth}
  \centering
  \textbf{Qwen3-8B}\par\smallskip
  \begin{tabular}{@{}lrrrr@{}}
    \toprule
    & \multicolumn{2}{c}{Greedy} & Trie & \\
    \cmidrule(lr){2-3}
    Method & EM & Inv & EM & $\Delta$ EM \\
    \midrule
    UniKD & 64.76 & 203 & 65.64 & $+0.89$ \\
    SPKD & 67.62 & 302 & 68.31 & $+0.69$ \\
    O-LoRA + UniKD & 62.76 & 224 & 62.93 & $+0.18$ \\
    O-LoRA + SPKD & \textbf{73.22} & \textbf{173} & \textbf{73.67} & $+0.44$ \\
    \bottomrule
  \end{tabular}
  \end{minipage}
  \caption{CLINC150 with greedy decoding and greedy decoding constrained by a prefix trie of all 150 valid labels. Each run uses 4,500 examples. The trie yields zero invalid outputs in every run. UniKD (tok) denotes the token-weighted 3B checkpoint used for this comparison, scoring 58.27\% EM with 148 invalid outputs. The final column reports the change in exact match in percentage points before rounding. Bold marks the highest EM and fewest invalid outputs in each block.}
  \label{tab:constrained-decoding}
\end{table}

\begin{table}[!htbp]
  \centering
  \footnotesize
  \setlength{\tabcolsep}{3pt}
  \begin{tabular}{@{}l*{12}{r}@{}}
    \toprule
    & \multicolumn{2}{c}{Overall} & \multicolumn{2}{c}{MNLI} & \multicolumn{2}{c}{CB}
    & \multicolumn{2}{c}{WiC} & \multicolumn{2}{c}{DBpedia} & \multicolumn{2}{c}{AG News} \\
    \cmidrule(lr){2-3}\cmidrule(lr){4-5}\cmidrule(lr){6-7}\cmidrule(lr){8-9}\cmidrule(lr){10-11}\cmidrule(lr){12-13}
    Method & EM & Inv & EM & Inv & EM & Inv & EM & Inv & EM & Inv & EM & Inv \\
    \midrule
    SeqLoRA & 80.50 & 127 & 71.00 & 0 & \textbf{87.50} & 0 & 65.83 & 0 & \textbf{97.78} & 1 & 87.01 & 126 \\
    UniKD ($\beta=0.10$) & 70.16 & 27 & 51.83 & 0 & 8.93 & 0 & 52.82 & 0 & 94.36 & \textbf{0} & \textbf{89.41} & 27 \\
    UniKD ($\beta=0.03$) & 68.68 & 64 & 31.50 & 0 & 8.93 & 0 & 50.00 & 0 & 96.68 & 1 & 89.08 & 63 \\
    UniKD ($\beta=0.01$) & 71.39 & 165 & 32.67 & 0 & 21.43 & 0 & 65.05 & 0 & 95.68 & 2 & 86.67 & 162 \\
    UniKD$_4$ & 77.98 & 58 & 58.16 & 0 & 58.93 & 0 & 61.13 & 0 & 96.53 & 1 & 88.83 & 57 \\
    SPKD w/o Lock & 81.22 & 214 & \textbf{81.94} & 0 & 83.93 & 0 & 66.61 & 0 & 97.53 & 1 & 86.51 & 213 \\
    \rowcolor{spkdTint} SPKD & \textbf{81.27} & \textbf{17} & 79.50 & 0 & 82.14 & 0 & \textbf{66.77} & 0 & 92.30 & \textbf{0} & 88.26 & \textbf{17} \\
    \bottomrule
  \end{tabular}
  \caption{Distillation weight and support lock ablations on Long-Seq CL with Qwen2.5-3B. The prototype objectives use the same historical instructions and options. The overall columns report macro exact match (EM, in percent) and total invalid outputs (Inv) across 69,844 examples. UniKD$_4$ uses $T=4$ and weight $0.10$. Bold marks the highest EM and fewest invalid outputs in each column. Columns with identical values use plain type.}
  \label{tab:long-weight-lock}
\end{table}
\setcounter{table}{\preverrorcount}
\endgroup

\FloatBarrier
\section{Detailed Gradient Comparisons}
\label{app:alignment}

\begin{table}[!htbp]
  \centering
  \small
  \setlength{\tabcolsep}{3.2pt}
\begin{tabular}{@{}llrD{.}{.}{1.3}D{.}{.}{2.2}D{.}{.}{1.3}D{.}{.}{2.2}D{.}{.}{1.3}D{.}{.}{2.2}@{}}
    \toprule
    Model & Task & $T$ & \multicolumn{2}{c}{All LoRA} & \multicolumn{2}{c}{LoRA $A$} & \multicolumn{2}{c}{LoRA $B$} \\
\cmidrule(lr){4-5}\cmidrule(lr){6-7}\cmidrule(lr){8-9}
     &  &  & \multicolumn{1}{c}{Cos$\uparrow$} & \multicolumn{1}{c}{Ratio} & \multicolumn{1}{c}{Cos$\uparrow$} & \multicolumn{1}{c}{Ratio} & \multicolumn{1}{c}{Cos$\uparrow$} & \multicolumn{1}{c}{Ratio} \\
    \midrule
    \multirow{4}{*}{Qwen3-8B} & \multirow{4}{*}{CLINC} & 1 & 0.562 & 2.14 & 0.937 & 2.23 & 0.516 & 2.13 \\
     &  & 2 & 0.656 & 2.03 & 0.966 & 1.97 & 0.576 & 2.04 \\
     &  & 3 & 0.781 & 1.05 & 0.966 & 1.21 & 0.727 & 1.00 \\
     &  & 4 & 0.907 & 1.06 & 0.991 & 1.15 & 0.879 & 1.02 \\
    \midrule
    \multirow{12}{*}{Qwen2.5-3B} & \multirow{4}{*}{CLINC} & 1 & 0.843 & 1.43 & 0.919 & 1.42 & 0.840 & 1.43 \\
     &  & 2 & 0.813 & 1.41 & 0.902 & 1.44 & 0.809 & 1.41 \\
     &  & 3 & 0.836 & 1.35 & 0.937 & 1.49 & 0.830 & 1.34 \\
     &  & 4 & 0.909 & 1.20 & 0.985 & 1.26 & 0.898 & 1.20 \\
    \cmidrule(l){2-9}
     & \multirow{4}{*}{MNLI} & 1 & 0.473 & 38.48 & 0.452 & 38.67 & 0.484 & 38.37 \\
     &  & 2 & 0.867 & 2.77 & 0.895 & 3.07 & 0.856 & 2.63 \\
     &  & 3 & 0.868 & 0.54 & 0.895 & 0.60 & 0.859 & 0.52 \\
     &  & 4 & 0.812 & 0.17 & 0.843 & 0.19 & 0.803 & 0.16 \\
    \cmidrule(l){2-9}
     & \multirow{4}{*}{DBpedia} & 1 & 0.524 & 4.60 & 0.557 & 6.39 & 0.528 & 4.00 \\
     &  & 2 & 0.895 & 1.46 & 0.922 & 1.58 & 0.881 & 1.39 \\
     &  & 3 & 0.920 & 1.22 & 0.940 & 1.26 & 0.906 & 1.18 \\
     &  & 4 & 0.854 & 1.29 & 0.857 & 1.42 & 0.856 & 1.23 \\
    \midrule
    \multirow{4}{*}{T5-base} & \multirow{4}{*}{DBpedia} & 1 & 0.832 & 0.81 & 0.900 & 0.71 & 0.818 & 0.84 \\
     &  & 2 & 0.864 & 0.86 & 0.925 & 0.71 & 0.855 & 0.89 \\
     &  & 3 & 0.673 & 0.97 & 0.779 & 0.85 & 0.662 & 0.99 \\
     &  & 4 & 0.761 & 0.80 & 0.515 & 0.97 & 0.774 & 0.79 \\
    \bottomrule
  \end{tabular}
  \caption{Continuation gradient fidelity. Cos and Ratio compare surrogate and historical continuation gradients at the same temperature. CLINC denotes CLINC150. All comparisons include EOS.}
  \label{tab:continuation-full}
\end{table}

\subsection{Evaluation Setup and Gradient Definitions}

Let $\mathcal{P}_{<k}=\{(q_h,y): h<k,\ y\in\mathcal{Y}_h\}$ be the earlier instruction and label prototypes. With fixed adapter weights, write $x_i^{\mathrm{hist}}$ and $x_i^{\mathrm{cur}}$ for the historical and current inputs. For loss $\mathcal F$ on output positions $\mathcal I$ at temperature $T$, define
\[
\begin{aligned}
g_{\mathrm{oracle}}
 &=\frac{1}{N}\sum_{i=1}^{N}\nabla_\theta
   \mathcal{F}(q_i,x_i^{\mathrm{hist}},y_i;\mathcal I,T),\\
g_{\mathrm{surr}}
 &=\frac{1}{N}\sum_{i=1}^{N}\nabla_\theta
   \mathcal{F}(q_i,x_i^{\mathrm{cur}},y_i;\mathcal I,T).
\end{aligned}
\]
For any parameter group $G$, such as all adapter weights, the input factors $A$, or the output factors $B$, we measure directional alignment and scale preservation via
\[
  \begin{aligned}
    \text{Cos}_G
      &= \frac{\langle g_{\text{surr},G}, g_{\text{oracle},G} \rangle}
              {\lVert g_{\text{surr},G} \rVert_2 \lVert g_{\text{oracle},G} \rVert_2}, \\
    \text{Ratio}_G
      &= \frac{\lVert g_{\text{surr},G} \rVert_2}
              {\lVert g_{\text{oracle},G} \rVert_2}.
  \end{aligned}
\]
The gradient subscripts $G$ restrict the vectors to parameter group $G$. Table~\ref{tab:continuation-full} compares both gradients at the same temperature.

\subsection{Measurement Settings}

Each case compares gradients on 200 historical and current inputs at fixed model weights. The Qwen CLINC150 cases use a shared prompt with 53 distinct seen first tokens. The MNLI and DBpedia cases use task-specific prompts.

\begin{figure}[!htbp]
  \centering
  \includegraphics[width=\textwidth]{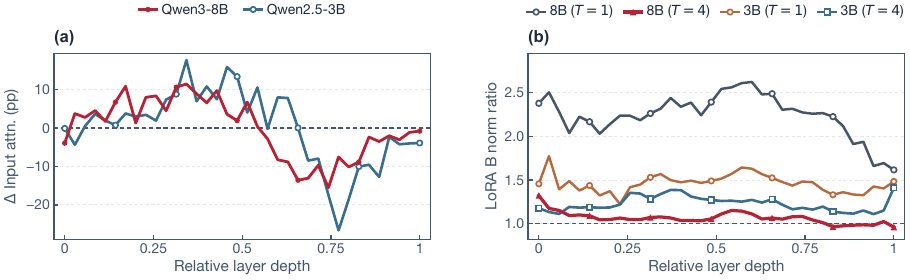}
  \caption{Layerwise gradient and attention measurements on Qwen2.5-3B and Qwen3-8B. Panel (a) subtracts first-token input attention from continuation input attention. Panel (b) shows the ratio of surrogate to oracle LoRA $B$ gradient norms. Shading marks the deepest third of layers.}
  \label{fig:layerwise-scale}
\end{figure}

\subsection{First-Token and Continuation Asymmetry}

First-token cosines at unit temperature are 0.265 and 0.183 on the 3B and 8B Qwen models. The 3B model's input attention drops from 19.6\% to 9.1\% in the deepest third of layers during continuation, consistent with the 8B pattern in the main text. Figure~\ref{fig:layerwise-scale} compares the depth profiles. For Qwen3-8B, an empty input lowers the EOS gradient cosine to $-0.12$.

\subsection{Exact First-Token KL Decomposition}

For a token $v$ in either partition $U$, write $p_X(v)=m_X(U)\tilde p_X(v\mid U)$, with $m_X(U)=P_X$ on the valid first-token support and $1-P_X$ on its complement. Substituting in the KL sum separates a log mass ratio from a log conditional ratio. Summing the mass parts over both partitions yields the Bernoulli KL in Section~\ref{sec:first-token-kl}, while each conditional KL inherits its teacher mass. The support term retains positive oracle cosine on DBpedia, reaching 0.74 for T5-base and 0.52 for Qwen2.5-3B. On shared-prompt CLINC150, $P_S>P_T$ on 66\% of 3B inputs and 78\% of 8B inputs. SymLock then reduces valid mass and yields more invalid outputs in all four comparisons (Table~\ref{tab:component-ablations}). In the instrumented Qwen2.5-3B run, the one-sided lock activates on 10,824 of 112,000 prototype evaluations and leaves the gradient unchanged on the others.

\subsection{Continuation Gradient Amplification and Temperature}
\label{app:temperature-analysis}

The output factor accounts for 88.6\% of the squared-norm increase in the Qwen3-8B comparison, with 71.0\% of the total increase coming from the deepest third. With $T^2$ compensation, the continuation logit derivative and the layer gradient are
\[
\begin{aligned}
 \frac{\partial\mathcal L_{\mathrm{cont}}(T)}{\partial z_S}
   &=T\bigl(p_S^{(T)}-p_T^{(T)}\bigr),\\
 \nabla_{B_\ell}\mathcal L
   &=\frac{\alpha}{r}\sum_t\delta_{t,\ell}(A_\ell h_{t,\ell})^\top ,
\end{aligned}
\]
where $\delta_{t,\ell}$ is the gradient with respect to the adapted layer's output. The non-EOS probability residual has 1.71 times the oracle norm on surrogate inputs, and the corresponding gradient ratio is 2.42. The softmax Jacobian $\operatorname{diag}(p)-pp^\top$ vanishes near a point mass. Figure~\ref{fig:layerwise-scale} and Table~\ref{tab:continuation-full} show how depth and temperature affect the ratios and alignment. On Qwen2.5-3B DBpedia, the first-token support cosine changes sign as temperature rises.

\subsection{Architectural Interaction Between Decoder-Only and Encoder-Decoder Models}
\label{sec:architectural-interaction}

The continuation norm ratio is 0.81 for T5-base on DBpedia at unit temperature. The Qwen cases in Table~\ref{tab:continuation-full} have ratios above one. T5-base passes source context to the decoder through cross-attention. The measurements on DBpedia and the training results on Long-Seq CL differ in both architecture and task setting across comparisons.

\FloatBarrier
\section{Cross-Family Gradient Measurements}
\label{app:cross-family}

We train a rank-8 adapter on the first two CLINC150 tasks for 150 updates each and freeze both endpoints. We then measure continuation gradients, including EOS, on 200 examples. At $T=3$, both models align better with their matched oracle than at unit temperature. The matched-oracle gradient for Llama is larger than its surrogate gradient (Table~\ref{tab:cross-family}).

\begin{table}[!htbp]
  \centering
  \footnotesize
  \setlength{\tabcolsep}{3pt}
\begin{tabular}{@{}lrD{.}{.}{1.3}D{.}{.}{2.2}D{.}{.}{1.3}D{.}{.}{2.2}D{.}{.}{1.3}D{.}{.}{2.2}@{}}
    \toprule
    Model & $T$ & \multicolumn{2}{c}{All LoRA} & \multicolumn{2}{c}{LoRA $A$} & \multicolumn{2}{c}{LoRA $B$} \\
\cmidrule(lr){3-4}\cmidrule(lr){5-6}\cmidrule(lr){7-8}
     &  & \multicolumn{1}{c}{Cos$\uparrow$} & \multicolumn{1}{c}{Ratio} & \multicolumn{1}{c}{Cos$\uparrow$} & \multicolumn{1}{c}{Ratio} & \multicolumn{1}{c}{Cos$\uparrow$} & \multicolumn{1}{c}{Ratio} \\
    \midrule
    \multirow{4}{*}{Llama-3.1-8B-Instruct} & 1 & 0.071 & 2.02 & 0.314 & 1.69 & 0.067 & 2.03 \\
     & 2 & 0.213 & 1.13 & 0.379 & 0.96 & 0.211 & 1.14 \\
     & 3 & 0.231 & 0.29 & 0.285 & 0.30 & 0.230 & 0.29 \\
     & 4 & 0.209 & 0.32 & 0.299 & 0.36 & 0.208 & 0.32 \\
    \midrule
    \multirow{4}{*}{Gemma 2 9B} & 1 & 0.379 & 1.52 & 0.575 & 2.15 & 0.375 & 1.50 \\
     & 2 & 0.371 & 1.55 & 0.616 & 2.35 & 0.364 & 1.53 \\
     & 3 & 0.722 & 1.26 & 0.883 & 1.31 & 0.711 & 1.26 \\
     & 4 & 0.696 & 1.02 & 0.885 & 0.95 & 0.681 & 1.02 \\
    \bottomrule
  \end{tabular}
  \caption{Continuation gradients on the additional model families. Each comparison uses the same temperature for the surrogate and historical inputs.}
  \label{tab:cross-family}
\end{table}

Figure~\ref{fig:temp-matrix} in Section~\ref{sec:temperature-linearization} compares both LoRA factors across the measured settings.

\FloatBarrier
\section{Support Lock Proof and Training Algorithm}
\label{app:support-verification}

\subsection{Prompt-Conditioned Support Construction}

Let $\kappa(q)$ be the key for instruction template $q$. Denote the tasks observed through the current task $k$ by $\mathcal{H}_{\le k}$. The valid first-token support is
\[
\begin{aligned}
 S_k(q)&=\{y_1 : h\in\mathcal{H}_{\le k},\ 
     \kappa(q_h)=\kappa(q),\\
     &\hspace{3.25em} y\in\mathcal{Y}_h\}.
\end{aligned}
\]
The key identifies the complete instruction and options. With a shared prompt, newly introduced classes enter the same support. Repeated first tokens count once.

\subsection{One-Sided Support Lock at Unit Temperature}

\noindent\textbf{Proof of Proposition~\ref{prop:support-lock}.}
Finite logits give $P,Q\in(0,1)$. For the active branch,
\[
 \partial_Q B(P,Q)=\frac{Q-P}{Q(1-Q)}.
\]
Both $B(P,P)$ and its derivative with respect to $Q$ are zero. Thus the active value and derivative join the inactive branch continuously at $Q=P$. The chain rule applies because softmax is smooth. For the student logit $z_v$, it gives
\[
 \partial_{z_v}Q=p_{S,1}(v)
                  \bigl(\mathbf{1}_{v\in S_k(q)}-Q\bigr).
\]
Multiplication by $\partial_Q B(P,Q)$ yields the stated signs in the active region. The inactive derivative is zero, including where $Q=P$. The expression for the loss depends on the distributions only through $P$ and $Q$, which proves invariance of its value under mass-preserving redistribution. \hfill$\square$

\subsection{Tempered Continuation Distillation and Training Objective}

\newcounter{algorithm}
\begin{center}
\refstepcounter{algorithm}\label{alg:st-pkd}
\small
\setlength{\tabcolsep}{3pt}
\begin{tabular}{@{}r@{\hspace{5pt}}p{\dimexpr.96\columnwidth-1.45em\relax}@{}}
\toprule
\multicolumn{2}{@{}l}{\textbf{Algorithm \thealgorithm: Classification at task $k\ge 2$}} \\
\midrule
1. & Copy the preceding adapter into the student and a frozen teacher. Add the current label inventory to the observed sets. \\
2. & For each batch, cycle through historical label prototypes and supply current inputs. Construct support sets using the prototype prompt keys. \\
3. & Accumulate the supervised loss on current labels. For each prototype, evaluate the teacher and student with the same prefixes, apply the support lock at the first token, and distill the remaining positions. \\
4. & Update the student adapter using the accumulated gradient. At the end of each task, retain the resulting adapter and the distinct instructions and label strings. \\
\bottomrule
\end{tabular}
\end{center}

\subsection{Synthetic Prototypes for Open Generation}

The final teacher for each task samples up to $M=32$ distinct paths from its format prompt with an empty input. Frozen paths keep natural EOS where present. During distillation, synthetic paths use nucleus mass $p=0.90$ at the first token. Classification labels use the exact label support.

\FloatBarrier
\section{TRACE-8 Task-Level Results}
\label{app:trace-results}

\begin{table}[!htbp]
  \centering
  \footnotesize
  \setlength{\tabcolsep}{1.5pt}

  \begin{tabular}{l*{5}{r}G*{2}{r}G*{2}{r}G*{2}{r}}
    \toprule
     & \multicolumn{5}{c}{Baselines} &  & \multicolumn{2}{c}{\shortstack{Standalone\\$\beta=0.50$}} &  & \multicolumn{2}{c}{\shortstack{O-LoRA\\$\beta=0.25$}} &  & \multicolumn{2}{c}{\shortstack{O-LoRA\\$\beta=0.50$}} \\
    \cmidrule(lr){2-6}\cmidrule(lr){8-9}\cmidrule(lr){11-12}\cmidrule(lr){14-15}
    Measure & \multicolumn{1}{c}{\scriptsize SeqLoRA} & \multicolumn{1}{c}{\scriptsize LwF} & \multicolumn{1}{c}{\scriptsize O-LoRA} & \multicolumn{1}{c}{\scriptsize N-LoRA} & \multicolumn{1}{c}{\scriptsize InfLoRA} &  & \multicolumn{1}{c}{\scriptsize UniKD} & \multicolumn{1}{c}{\scriptsize SPKD} &  & \multicolumn{1}{c}{\scriptsize UniKD} & \multicolumn{1}{c}{\scriptsize SPKD} &  & \multicolumn{1}{c}{\scriptsize UniKD} & \multicolumn{1}{c}{\scriptsize SPKD} \\
    \midrule
    C-STANCE & 53.45 & 51.45 & 51.60 & 51.65 & 46.00 &  & 46.70 & \textbf{55.15} &  & 50.85 & 54.45 &  & 49.70 & 53.80 \\
    FOMC & 61.49 & 58.67 & 57.26 & 57.26 & \textbf{67.74} &  & \textbf{67.74} & 64.72 &  & 65.52 & 61.49 &  & 64.31 & 65.52 \\
    MeetingBank & 14.49 & 13.41 & 38.98 & 32.43 & \textbf{43.77} &  & 31.24 & 38.17 &  & 42.67 & 43.73 &  & 42.12 & 43.59 \\
    Py150 & 56.11 & 60.28 & 60.64 & 59.17 & 57.25 &  & 59.03 & 59.77 &  & 60.55 & 60.51 &  & \textbf{60.78} & 60.35 \\
    ScienceQA & 80.30 & 81.00 & 83.60 & 80.05 & 81.95 &  & 81.80 & 81.10 &  & 82.40 & 83.85 &  & 83.10 & \textbf{83.95} \\
    NumGLUE-cm & 59.26 & 59.26 & 54.32 & 53.09 & 48.15 &  & 56.79 & 54.32 &  & 58.02 & \textbf{62.96} &  & 59.26 & 59.26 \\
    NumGLUE-ds & 60.92 & \textbf{63.08} & 61.85 & 58.15 & 58.46 &  & 59.08 & 60.00 &  & 60.31 & 62.46 &  & 60.31 & 58.77 \\
    20Minuten & 40.10 & 40.19 & 39.96 & 39.71 & 40.24 &  & 39.93 & \textbf{40.86} &  & 40.06 & 39.56 &  & 40.63 & 40.14 \\
    \midrule
    OP & 53.27 & 53.42 & 56.03 & 53.94 & 55.45 &  & 55.29 & 56.76 &  & 57.55 & \textbf{58.63} &  & 57.53 & 58.17 \\
    Closed mean & 65.08 & 63.71 & 64.15 & 62.99 & 65.23 &  & 65.41 & 66.99 &  & 66.26 & 66.60 &  & 65.70 & \textbf{67.76} \\
    Open mean & 46.18 & 47.24 & 51.15 & 48.51 & 49.57 &  & 49.21 & 50.62 &  & 52.32 & \textbf{53.85} &  & 52.62 & 52.42 \\
    BWT & $-6.35$ & $-6.95$ & $-2.23$ & $-5.43$ & $-1.89$ &  & $-3.66$ & $-2.12$ &  & $-1.01$ & $-0.57$ &  & $-1.41$ & $\mathbf{-0.32}$ \\
    \bottomrule
    \end{tabular}
  \caption{Final TRACE-8 scores in the default order. LwF uses $\beta=0.10$. Task scores and means are scaled by 100. BWT is in points. Bold marks the highest reported value for each measure.}
  \label{tab:trace-detail}
\end{table}

\begin{table}[!htbp]
  \centering
  \footnotesize
  \setlength{\tabcolsep}{2pt}

  \begin{tabular}{l*{2}{r}G*{2}{r}G*{2}{r}}
    \toprule
     & \multicolumn{2}{c}{Baselines} &  & \multicolumn{2}{c}{\shortstack{Standalone\\$\beta=0.50$}} &  & \multicolumn{2}{c}{\shortstack{O-LoRA\\$\beta=0.25$}} \\
    \cmidrule(lr){2-3}\cmidrule(lr){5-6}\cmidrule(lr){8-9}
    Measure & SeqLoRA & O-LoRA &  & UniKD & SPKD &  & UniKD & SPKD \\
    \midrule
    C-STANCE & 51.65 & \textbf{53.90} &  & 50.85 & 50.15 &  & 49.95 & 51.35 \\
    FOMC & 63.91 & 63.71 &  & 59.07 & \textbf{64.11} &  & 63.51 & 61.90 \\
    MeetingBank & 37.06 & 41.76 &  & 40.56 & 40.95 &  & \textbf{43.48} & 43.39 \\
    Py150 & 57.87 & 58.77 &  & 59.64 & 59.69 &  & 59.75 & \textbf{60.17} \\
    ScienceQA & 75.50 & 77.05 &  & 80.05 & 81.45 &  & \textbf{81.75} & 81.25 \\
    NumGLUE-cm & 51.85 & 53.09 &  & 54.32 & 58.02 &  & \textbf{59.26} & \textbf{59.26} \\
    NumGLUE-ds & 52.62 & 56.92 &  & \textbf{59.38} & 57.23 &  & 56.00 & 56.62 \\
    20Minuten & 38.43 & \textbf{40.32} &  & 39.70 & 40.04 &  & 40.06 & 39.80 \\
    \midrule
    OP & 53.61 & 55.69 &  & 55.45 & 56.46 &  & \textbf{56.72} & \textbf{56.72} \\
    Closed mean & 63.69 & 64.89 &  & 63.32 & \textbf{65.24} &  & 65.07 & 64.83 \\
    Open mean & 47.56 & 50.17 &  & 50.72 & 51.19 &  & 51.71 & \textbf{51.85} \\
    BWT & $-5.09$ & $-2.89$ &  & $-2.38$ & $-1.35$ &  & $\mathbf{-0.79}$ & $-2.17$ \\
    \bottomrule
    \end{tabular}
  \caption{Final TRACE-8 scores in reverse training order, from 20Minuten to C-STANCE. Measures follow Table~\ref{tab:trace-detail}. Bold marks the highest value on each row, including rounded ties.}
  \label{tab:trace-reverse-detail}
\end{table}

\begingroup
\edef\prevtracecount{\number\value{table}}
\setcounter{table}{0}
\renewcommand{\thetable}{G.\arabic{table}}
\renewcommand{\theHtable}{appendixG.\arabic{table}}
\begin{table}[!htbp]
  \centering
  \footnotesize
  \setlength{\tabcolsep}{3.5pt}
  \begin{minipage}[t]{.41\textwidth}
    \centering
    \textbf{A. Aggregate scores}\par\smallskip
    \begin{tabular}{@{}lrrrr@{}}
      \toprule
      Measure & UniKD & Hard CE & w/o Lock & SPKD \\
      \midrule
      OP & 55.76 & 52.83 & 55.30 & \textbf{56.31} \\
      BWT & $-2.41$ & $-6.64$ & $-3.56$ & $\mathbf{-2.18}$ \\
      $\mathrm{Acq}_{\mathrm{old}}$ & 60.38 & \textbf{61.30} & 61.12 & 60.71 \\
      $\mathrm{AP}_{\mathrm{old}}$ & 57.97 & 54.66 & 57.56 & \textbf{58.53} \\
      Closed mean & \textbf{65.67} & 62.37 & 64.46 & 64.75 \\
      Open mean & 49.81 & 47.10 & 49.80 & \textbf{51.24} \\
      \bottomrule
    \end{tabular}
  \end{minipage}\hspace{1.1em}
  \begin{minipage}[t]{.48\textwidth}
    \centering
    \textbf{B. Final task scores}\par\smallskip
    \begin{tabular}{@{}lrrrr@{}}
      \toprule
      Measure & UniKD & Hard CE & w/o Lock & SPKD \\
      \midrule
      C-STANCE & \textbf{51.75} & 50.25 & 50.80 & 51.45 \\
      FOMC & \textbf{63.91} & 58.47 & 61.49 & 61.49 \\
      MeetingBank & 30.31 & 16.32 & \textbf{38.26} & 35.74 \\
      Py150 & 59.22 & 55.88 & \textbf{60.03} & 58.90 \\
      ScienceQA & \textbf{81.35} & 78.40 & 81.10 & 81.30 \\
      NumGLUE-cm & \textbf{62.96} & 61.73 & 50.62 & 60.49 \\
      NumGLUE-ds & 56.31 & \textbf{61.54} & 60.62 & 60.31 \\
      20Minuten & 40.26 & 40.04 & 39.49 & \textbf{40.77} \\
      \bottomrule
    \end{tabular}
  \end{minipage}
  \caption{TRACE-8 with fixed prototype paths on Qwen2.5-3B. All four objectives reuse the frozen paths from default-order UniKD, with one run per objective and the same 7,794 final test examples. Hard CE and w/o Lock supervise only continuation tokens, with hard targets and softened teacher distributions, respectively. Scores are scaled by 100. BWT is in percentage points. Bold marks the highest value in each row.}
  \label{tab:trace-fixed-path}
\end{table}
\setcounter{table}{\prevtracecount}
\endgroup

\begin{figure}[!htbp]
  \centering
  \vspace*{8pt}
  \includegraphics[width=\textwidth,pagebox=mediabox]{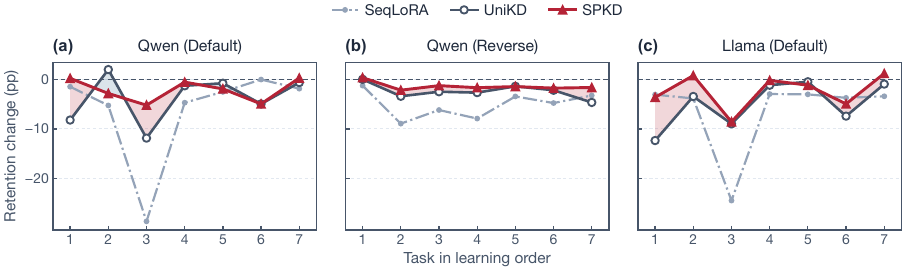}
  \caption{Task-level retention on three TRACE-8 sequences. Each point is the final score minus the score at acquisition for one of the first seven tasks in learning order. Red and gray shading mark gains and losses for SPKD relative to UniKD.}
  \label{fig:trace-retention}
\end{figure}

\begin{table}[!htbp]
  \centering
  \footnotesize
  \setlength{\tabcolsep}{2.5pt}

  \begin{tabular}{l*{5}{r}G*{2}{r}G*{2}{r}}
    \toprule
     & \multicolumn{5}{c}{Baselines} &  & \multicolumn{2}{c}{\shortstack{Standalone\\$\beta=0.50$}} &  & \multicolumn{2}{c}{\shortstack{O-LoRA\\$\beta=0.25$}} \\
    \cmidrule(lr){2-6}\cmidrule(lr){8-9}\cmidrule(lr){11-12}
    Measure & \multicolumn{1}{c}{\scriptsize SeqLoRA} & \multicolumn{1}{c}{\scriptsize O-LoRA} & \multicolumn{1}{c}{\scriptsize LwF} & \multicolumn{1}{c}{\scriptsize N-LoRA} & \multicolumn{1}{c}{\scriptsize InfLoRA} &  & UniKD & SPKD &  & UniKD & SPKD \\
    \midrule
    C-STANCE & 50.15 & 50.25 & 48.55 & 50.30 & 43.60 &  & 40.85 & 49.60 &  & 49.30 & \textbf{51.45} \\
    FOMC & 62.50 & 64.31 & 63.71 & 66.33 & 66.13 &  & 64.92 & \textbf{68.55} &  & 67.34 & 66.33 \\
    MeetingBank & 20.98 & 41.03 & 11.50 & 34.90 & 41.38 &  & 35.94 & 36.83 &  & \textbf{44.41} & 43.84 \\
    Py150 & 54.44 & 57.32 & 54.62 & 56.68 & 57.16 &  & 56.52 & 57.31 &  & \textbf{58.40} & 58.06 \\
    ScienceQA & 86.45 & 89.05 & 87.50 & 87.10 & 83.20 &  & 87.95 & 87.90 &  & 88.40 & \textbf{89.10} \\
    NumGLUE-cm & 56.79 & 55.56 & 59.26 & \textbf{66.67} & 53.09 &  & 58.02 & 48.15 &  & 64.20 & 58.02 \\
    NumGLUE-ds & 60.31 & 63.69 & 62.77 & 61.54 & 64.00 &  & 63.38 & 63.08 &  & \textbf{65.85} & 64.00 \\
    20Minuten & 39.73 & 40.54 & 40.38 & 40.22 & 38.79 &  & 40.41 & 40.61 &  & 40.00 & \textbf{40.71} \\
    \midrule
    OP & 53.92 & 57.72 & 53.54 & 57.97 & 55.92 &  & 56.00 & 56.50 &  & \textbf{59.74} & 58.94 \\
    Closed mean & 66.37 & 67.87 & 66.59 & 67.91 & 64.31 &  & 64.57 & 68.68 &  & 68.35 & \textbf{68.96} \\
    Open mean & 46.45 & 51.63 & 45.71 & 52.00 & 50.88 &  & 50.86 & 49.20 &  & \textbf{54.57} & 52.93 \\
    BWT & $-6.34$ & $-1.88$ & $-6.80$ & $-1.32$ & $-2.73$ &  & $-4.95$ & $-2.34$ &  & $\mathbf{-0.38}$ & $-0.69$ \\
    \bottomrule
    \end{tabular}
  \caption{Llama-3.2-3B-Instruct on TRACE-8 in default order. Task scores and means are scaled by 100. BWT is in points. Bold marks the best reported value.}
  \label{tab:llama-detail}
\end{table}

Table~\ref{tab:protocol-trace} reports the task metrics and decoding limits. The tasks include stance \citep{zhao-etal-2023-c}, financial statements \citep{shah-etal-2023-trillion}, meeting summaries \citep{hu-etal-2023-meetingbank,lin-2004-rouge}, code \citep{raychev2016probabilistic}, science questions \citep{lu2022scienceqa}, numerical reasoning \citep{mishra-etal-2022-numglue}, and simplification \citep{rios-etal-2021-new,xu-etal-2016-optimizing}. ScienceQA accuracy scores the first answer character, while distillation uses synthetic explanations. Tables~\ref{tab:trace-detail} and~\ref{tab:trace-reverse-detail} give both Qwen orders, and Figure~\ref{fig:trace-retention} compares retention by task. Table~\ref{tab:llama-detail} gives standalone and O-LoRA results for Llama with the same default order, prompts, metrics, and limits \citep{meta2024llama32}.

\FloatBarrier
\section{Standard CL Task-Level Results}
\label{app:standard-detail}

Standard CL uses task-specific prompts and 7,600 test examples per task. Table~\ref{tab:standard-detail} averages EM and sums invalid counts. On DBpedia, every final InfLoRA prediction is invalid, and nearly all reach the decoding cap without EOS.

\begin{table}[!htbp]
  \centering
  \scriptsize
  \setlength{\tabcolsep}{2pt}

  \textbf{A. Qwen2.5-3B}\par\smallskip
  \begin{tabular}{l*{2}{r}G*{2}{r}G*{2}{r}G*{2}{r}G*{2}{r}G*{2}{r}}
    \toprule
    Method & \multicolumn{2}{c}{AG News} &  & \multicolumn{2}{c}{DBpedia} &  & \multicolumn{2}{c}{Yahoo} &  & \multicolumn{2}{c}{Yelp} &  & \multicolumn{2}{c}{Amazon} &  & \multicolumn{2}{c}{Overall} \\
\cmidrule(lr){2-3}\cmidrule(lr){5-6}\cmidrule(lr){8-9}\cmidrule(lr){11-12}\cmidrule(lr){14-15}\cmidrule(lr){17-18}
     & \multicolumn{1}{c}{EM$\uparrow$} & \multicolumn{1}{c}{Inv$\downarrow$} &  & \multicolumn{1}{c}{EM$\uparrow$} & \multicolumn{1}{c}{Inv$\downarrow$} &  & \multicolumn{1}{c}{EM$\uparrow$} & \multicolumn{1}{c}{Inv$\downarrow$} &  & \multicolumn{1}{c}{EM$\uparrow$} & \multicolumn{1}{c}{Inv$\downarrow$} &  & \multicolumn{1}{c}{EM$\uparrow$} & \multicolumn{1}{c}{Inv$\downarrow$} &  & \multicolumn{1}{c}{EM$\uparrow$} & \multicolumn{1}{c}{Inv$\downarrow$} \\
    \midrule
    MTL & 92.17 & 0 &  & 98.89 & 1 &  & 75.67 & 0 &  & 67.96 & 0 &  & 64.29 & 0 &  & 79.80 & 1 \\
    SeqLoRA & 85.95 & 105 &  & \textbf{98.41} & 1 &  & 73.38 & 1 &  & 64.70 & 0 &  & 62.59 & \textbf{0} &  & 77.01 & 107 \\
    LwF & 87.38 & 28 &  & 97.80 & 1 &  & 73.68 & 1 &  & 65.87 & 0 &  & 62.57 & \textbf{0} &  & 77.46 & 30 \\
    O-LoRA & 84.00 & 357 &  & 97.75 & 1 &  & \textbf{75.14} & \textbf{0} &  & 63.17 & 0 &  & 60.04 & \textbf{0} &  & 76.02 & 358 \\
    N-LoRA & 89.71 & 5 &  & 96.05 & 3 &  & 74.01 & \textbf{0} &  & 62.55 & 0 &  & 60.20 & \textbf{0} &  & 76.51 & 8 \\
    InfLoRA & 57.84 & 1,786 &  & 98.22 & 2 &  & 72.00 & 11 &  & 64.46 & 0 &  & 61.42 & \textbf{0} &  & 70.79 & 1,799 \\
    UniKD & 90.43 & \textbf{0} &  & 97.45 & \textbf{0} &  & 73.26 & \textbf{0} &  & \textbf{65.91} & 0 &  & 62.68 & \textbf{0} &  & \textbf{77.95} & \textbf{0} \\
    \rowcolor{spkdTint} SPKD & 88.36 & \textbf{0} &  & 96.72 & \textbf{0} &  & 74.04 & \textbf{0} &  & 65.80 & 0 &  & \textbf{62.78} & 1 &  & 77.54 & 1 \\
    O-LoRA + UniKD & \textbf{90.71} & 2 &  & 98.37 & 1 &  & 74.34 & \textbf{0} &  & 64.08 & 0 &  & 60.78 & \textbf{0} &  & 77.66 & 3 \\
    \rowcolor{spkdTint} O-LoRA + SPKD & 89.75 & \textbf{0} &  & 97.49 & 1 &  & 74.11 & \textbf{0} &  & 63.59 & 0 &  & 60.41 & \textbf{0} &  & 77.07 & 1 \\
    \bottomrule
  \end{tabular}
  \par\medskip
  \textbf{B. T5-base}\par\smallskip
  \begin{tabular}{l*{2}{r}G*{2}{r}G*{2}{r}G*{2}{r}G*{2}{r}G*{2}{r}}
    \toprule
    Method & \multicolumn{2}{c}{AG News} &  & \multicolumn{2}{c}{DBpedia} &  & \multicolumn{2}{c}{Yahoo} &  & \multicolumn{2}{c}{Yelp} &  & \multicolumn{2}{c}{Amazon} &  & \multicolumn{2}{c}{Overall} \\
\cmidrule(lr){2-3}\cmidrule(lr){5-6}\cmidrule(lr){8-9}\cmidrule(lr){11-12}\cmidrule(lr){14-15}\cmidrule(lr){17-18}
     & \multicolumn{1}{c}{EM$\uparrow$} & \multicolumn{1}{c}{Inv$\downarrow$} &  & \multicolumn{1}{c}{EM$\uparrow$} & \multicolumn{1}{c}{Inv$\downarrow$} &  & \multicolumn{1}{c}{EM$\uparrow$} & \multicolumn{1}{c}{Inv$\downarrow$} &  & \multicolumn{1}{c}{EM$\uparrow$} & \multicolumn{1}{c}{Inv$\downarrow$} &  & \multicolumn{1}{c}{EM$\uparrow$} & \multicolumn{1}{c}{Inv$\downarrow$} &  & \multicolumn{1}{c}{EM$\uparrow$} & \multicolumn{1}{c}{Inv$\downarrow$} \\
    \midrule
    MTL & 89.59 & 0 &  & 97.92 & 1 &  & 72.05 & 0 &  & 63.36 & 0 &  & 59.97 & 0 &  & 76.58 & 1 \\
    SeqLoRA & 46.86 & 2,207 &  & 54.92 & 3,026 &  & 40.24 & 1,884 &  & 56.54 & \textbf{0} &  & 53.41 & \textbf{0} &  & 50.39 & 7,117 \\
    LwF & 59.97 & 1,627 &  & 38.54 & 4,630 &  & 16.13 & 5,694 &  & 58.58 & \textbf{0} &  & 54.43 & \textbf{0} &  & 45.53 & 11,951 \\
    O-LoRA & 54.89 & 2,103 &  & 71.96 & 537 &  & 66.22 & 32 &  & 57.82 & 6 &  & 54.95 & 1 &  & 61.17 & 2,679 \\
    N-LoRA & 60.88 & 1,739 &  & 54.62 & 1,892 &  & 38.49 & 758 &  & 56.37 & 1 &  & 54.58 & \textbf{0} &  & 52.99 & 4,390 \\
    InfLoRA & 22.64 & 5,399 &  & 0.00 & 7,600 &  & 36.49 & 1,182 &  & 55.99 & 6 &  & 53.78 & 1 &  & 33.78 & 14,188 \\
    UniKD & \textbf{84.46} & 60 &  & 59.83 & 1,007 &  & 58.09 & 676 &  & 57.39 & \textbf{0} &  & 53.41 & \textbf{0} &  & 62.64 & 1,743 \\
    \rowcolor{spkdTint} SPKD & 74.83 & 1 &  & 83.50 & 534 &  & 62.41 & 1 &  & 55.22 & \textbf{0} &  & 52.88 & \textbf{0} &  & 65.77 & 536 \\
    \rowcolor{spkdTint} SPKD$_2$ & 48.89 & 2 &  & 67.55 & 190 &  & 52.83 & \textbf{0} &  & 55.59 & \textbf{0} &  & 52.53 & \textbf{0} &  & 55.48 & 192 \\

    O-LoRA + UniKD & 82.79 & 3 &  & 91.87 & 15 &  & \textbf{66.28} & 46 &  & 58.50 & \textbf{0} &  & \textbf{56.95} & 5 &  & \textbf{71.28} & 69 \\
    \rowcolor{spkdTint} O-LoRA + SPKD & 71.26 & \textbf{0} &  & \textbf{93.66} & \textbf{14} &  & 64.79 & 6 &  & \textbf{59.08} & \textbf{0} &  & 55.84 & 4 &  & 68.93 & \textbf{24} \\
    \bottomrule
  \end{tabular}
  \caption{Standard CL task-level results on Qwen2.5-3B and T5-base. Bold marks the best continual-learning EM and fewest invalid outputs within each panel. Shared values use plain type when all methods with reported results tie. MTL serves as a reference.}
  \label{tab:standard-detail}
\end{table}

\FloatBarrier
\section{Compute and Prototype Storage}
\label{app:resources}

Table~\ref{tab:resources} includes teacher scoring, prototype construction time, and storage.

\begin{table}[!htbp]
\centering
  \small
  \setlength{\tabcolsep}{10pt}
  \begin{tabular}{llrrrr}
    \toprule
    Benchmark & Method & \shortstack[r]{Time per step\\(s)} & \shortstack[r]{Peak memory\\(GiB)} & \shortstack[r]{Prototype size\\(KiB)} & \shortstack[r]{Construction\\(s)} \\
    \midrule
    CLINC150 & UniKD & 3.847 & 11.93 & 1.73 & Predefined \\
    \rowcolor{spkdTint} CLINC150 & SPKD & \textbf{3.685} & \textbf{11.92} & 1.73 & Predefined \\
    TRACE-8 & UniKD & \textbf{14.774} & 12.84 & 263.9 & 181.2 \\
    \rowcolor{spkdTint} TRACE-8 & SPKD & 14.900 & 12.84 & \textbf{260.5} & \textbf{168.9} \\
    \bottomrule
  \end{tabular}
  \caption{Training and prototype costs on Qwen2.5-3B. Step time averages 20 synchronized updates after five warmup steps and includes teacher scoring. Peak memory reports allocated device memory. For TRACE-8, construction sums the times for all six synthetic prototype sets for MeetingBank, Py150, ScienceQA, NumGLUE-cm, NumGLUE-ds, and 20Minuten. Bold marks lower costs within each benchmark when reported values differ.}
  \label{tab:resources}
\end{table}

\FloatBarrier
\section{Statistical Significance}\label{app:stats}

Example-level tests compare predictions on the same test items from two frozen checkpoints. For CLINC150, the exact two-sided McNemar test uses the counts of examples answered correctly by just one method. For multi-task macro averages, a task-stratified paired bootstrap resamples examples independently within each task and gives each task equal weight. All confidence intervals use the 2.5th and 97.5th percentiles of 10,000 resamples with seed 42. For the two-sided bootstrap tests, we subtract the observed difference from each replicate and count absolute deviations at least as large as the observed absolute difference. We add one to both this count and the number of resamples. Holm correction covers all comparisons in Panel A.

Run-level tests measure variation over training seeds. We take the difference between methods within each seed and apply a two-sided one-sample $t$-test to the three differences. These tests have two degrees of freedom and limited power. Panel B gives unadjusted $p$-values for this separate set of tests.

\setcounter{table}{0}
\renewcommand{\thetable}{J.\arabic{table}}
\renewcommand{\theHtable}{appendixJ.\arabic{table}}
\medskip
\noindent\begin{minipage}{\textwidth}
  \makeatletter
  \def\@captype{table}
  \makeatother
  \centering
  \footnotesize
  \setlength{\tabcolsep}{3.0pt}
  \renewcommand{\arraystretch}{1.05}
  \begin{tabular}{@{}llrclrr@{}}
    \toprule
    \multicolumn{7}{@{}l}{\textbf{A. Example-level paired tests on shared test sets}} \\
    \midrule
    Benchmark / Backbone & Comparison & $\Delta$ (pp) & 95\% CI & Test & $p$ & $p_{\mathrm{Holm}}$ \\
    \midrule
    CLINC150 / Qwen2.5-3B & SPKD vs SeqLoRA & $+16.42$ & $[14.98, 17.82]$ & Exact (957/218) & $<10^{-4}$ & $<10^{-4}$ \\
     & SPKD vs UniKD & $+5.64$ & $[4.42, 6.82]$ & Exact (520/266) & $<10^{-4}$ & $<10^{-4}$ \\
     & O-LoRA: SPKD vs UniKD & $+7.29$ & $[6.02, 8.60]$ & Exact (608/280) & $<10^{-4}$ & $<10^{-4}$ \\
     & InfLoRA: SPKD vs UniKD & $+12.42$ & $[10.98, 13.84]$ & Exact (836/277) & $<10^{-4}$ & $<10^{-4}$ \\
     & SPKD vs w/o Lock & $+2.02$ & $[1.18, 2.89]$ & Exact (237/146) & $<10^{-4}$ & $<10^{-4}$ \\
     & SPKD vs SymLock & $+7.71$ & $[6.58, 8.89]$ & Exact (530/183) & $<10^{-4}$ & $<10^{-4}$ \\
     & Trie: SPKD vs UniKD (tok) & $+8.31$ & $[7.09, 9.56]$ & Exact (603/229) & $<10^{-4}$ & $<10^{-4}$ \\
    \addlinespace[3pt]
    CLINC150 / Qwen3-8B & SPKD vs UniKD & $+2.87$ & $[1.69, 4.04]$ & Exact (433/304) & $<10^{-4}$ & $<10^{-4}$ \\
     & O-LoRA: SPKD vs UniKD & $+10.47$ & $[9.20, 11.69]$ & Exact (671/200) & $<10^{-4}$ & $<10^{-4}$ \\
     & SPKD vs NormMatch & $+2.27$ & $[1.07, 3.47]$ & Exact (425/323) & 0.0002 & 0.0013 \\
    \addlinespace[3pt]
    Long-Seq CL / Qwen2.5-3B & SPKD vs UniKD & $+11.11$ & $[9.81, 12.34]$ & Strat. bootstrap & $<10^{-4}$ & 0.0009 \\
     & O-LoRA: SPKD vs UniKD & $+4.58$ & $[3.30, 5.77]$ & Strat. bootstrap & $<10^{-4}$ & 0.0009 \\
     & SPKD vs SeqLoRA & $+0.78$ & $[0.03, 1.50]$ & Strat. bootstrap & 0.0375 & 0.1500 \\
    \addlinespace[3pt]
    Standard CL / T5-base & SPKD vs UniKD & $+3.13$ & $[2.70, 3.56]$ & Strat. bootstrap & $<10^{-4}$ & 0.0009 \\
    \addlinespace[3pt]
    TRACE-8 / Qwen2.5-3B & SPKD vs UniKD (default) & $+1.47$ & $[0.36, 2.55]$ & Strat. bootstrap & 0.0074 & 0.0370 \\
     & SPKD vs UniKD (reverse) & $+1.01$ & $[-0.49, 2.54]$ & Strat. bootstrap & 0.1998 & 0.3996 \\
     & SPKD vs UniKD (fixed paths) & $+0.55$ & $[-0.53, 1.63]$ & Strat. bootstrap & 0.3209 & 0.3996 \\
     & O-LoRA: SPKD vs UniKD & $+1.08$ & $[-0.21, 2.36]$ & Strat. bootstrap & 0.1011 & 0.3033 \\
    \bottomrule
  \end{tabular}
  \par\medskip
  \begin{tabular}{@{}llcrr@{}}
    \toprule
    \multicolumn{5}{@{}l}{\textbf{B. Run-level paired $t$-tests across three training seeds}} \\
    \midrule
    Benchmark & Comparison and metric & Mean $\pm$ SD & $t$ ($df=2$) & $p$ \\
    \midrule
    CLINC150 & SPKD vs w/o Lock, EM & $+1.44\pm0.57$ & $+4.412$ & 0.0477 \\
     & SPKD vs w/o Lock, Inv & $-7.00\pm23.90$ & $-0.507$ & 0.6623 \\
     & SPKD vs SymLock, EM & $+5.58\pm5.23$ & $+1.849$ & 0.2058 \\
     & SPKD vs SymLock, Inv & $-255.67\pm49.32$ & $-8.979$ & 0.0122 \\
    \addlinespace[3pt]
    TRACE-8 default & SPKD vs UniKD, OP & $+2.64\pm1.06$ & $+4.339$ & 0.0492 \\
     & SPKD vs UniKD, BWT & $+3.27\pm1.62$ & $+3.511$ & 0.0724 \\
     & SPKD vs UniKD, $\mathrm{AP}_{\mathrm{old}}$ & $+2.96\pm1.28$ & $+4.003$ & 0.0571 \\
    \bottomrule
  \end{tabular}
  \captionsetup{hypcap=false}
  \caption{Statistical tests for SPKD comparisons. Differences subtract the comparator from SPKD. Panel A uses 4,500 examples for each CLINC150 comparison, 69,844 for Long-Seq CL, 38,000 for Standard CL, and 7,794 for TRACE-8. The TRACE-8 O-LoRA comparison uses the default order. Exact test counts are $n_{10}/n_{01}$ for examples answered correctly by SPKD alone and by the comparator alone. The trie comparison uses the token-weighted checkpoint from Appendix Table~\ref{tab:constrained-decoding}. Panel B reports differences in points for all metrics except Inv, which counts invalid outputs. SD is the sample standard deviation.}
  \label{tab:statistical-significance}
\end{minipage}\par

\end{document}